\pdfoutput=1
\documentclass[letterpaper]{article}
\usepackage[preprint]{aaai2027_preprint}
\usepackage[hyphens]{url}
\usepackage{graphicx}
\usepackage{natbib}
\usepackage{caption}
\usepackage{amsmath}
\usepackage{amssymb}
\usepackage{booktabs}
\usepackage{array}
\usepackage{multirow}
\usepackage{colortbl}
\usepackage{algorithm}
\usepackage{algorithmic}
\usepackage[percent]{overpic}
\usepackage{tcolorbox}
\usepackage[
  colorlinks=true,
  linkcolor=blue!55!black,
  citecolor=blue!55!black,
  urlcolor=blue!55!black,
  bookmarksopen=true
]{hyperref}

\newcommand{\posdelta}[1]{\(+#1\)}
\newcommand{\negdelta}[1]{\(-#1\)}
\newcommand{\zerodelta}{\(+0.0\)}
\newcommand{\appentry}[2]{\noindent\hyperref[#1]{#2}\nobreak\dotfill\mbox{\pageref{#1}}\par}
\newcommand{\appsubentry}[2]{\noindent\hspace*{1.5em}\hyperref[#1]{#2}\nobreak\dotfill\mbox{\pageref{#1}}\par}

\title{Seeing the Conflict, Choosing Wrong: Diagnosing Explicit Reasoning Under Multimodal Knowledge Conflict}
\author{
    Xingming Li\textsuperscript{\rm 1,\rm 2},
    Xixiang He\textsuperscript{\rm 1,\rm 2},
    Qiyao Sun\textsuperscript{\rm 1,\rm 2},
    Ao Cheng\textsuperscript{\rm 1,\rm 2},
    Xuanyu Ji\textsuperscript{\rm 1,\rm 2},
    Qingyong Hu\textsuperscript{\rm 2}\corresponding
}
\affiliations{
    \textsuperscript{\rm 1}National University of Defense Technology, Changsha, China\\
    \textsuperscript{\rm 2}Intelligent Game and Decision Lab, Beijing, China\\
    \{lixingming, hexixiang, sunqiyao18, chengao18, jixuanyu18\}@nudt.edu.cn, huqingyong15@outlook.com
}

\begin{document}

\maketitle
\thispagestyle{plain}

\begin{abstract}
Explicit reasoning improves performance on complex tasks by allocating additional computation before answering. Whether these gains extend to multimodal knowledge conflict remains unclear, because visual evidence, textual context, and parametric priors may support different answers. Existing evaluations mostly cover one source pair or a fixed direction, making it difficult to distinguish source-dependent response patterns from correctness. We introduce \textbf{KC-Triad}, a benchmark covering all pairwise conflicts among these sources in both directions, to examine how explicit reasoning changes final decisions and the underlying process. Across models, explicit reasoning does not consistently improve conflict resolution: responses shift toward parametric priors and generally toward textual context in their respective conflicts with visual evidence, improving accuracy in some directions and reducing it in others. Process analysis reveals a \textbf{binding--selection gap}: models increasingly identify which answer each source supports, yet this does not reliably guide the final choice. As answer generation increasingly depends on the accumulated reasoning trace, we introduce \textbf{T}ask \textbf{C}onditioned \textbf{R}easoning \textbf{R}outing (TCRR), which reweights attention over the completed trace using task attention ratios without additional training. TCRR improves accuracy in 11 of 12 model--configuration settings, with mean gains of 4.06 and 6.91 percentage points, showing that task-conditioned reweighting of a fixed trace can improve conflict resolution.
\end{abstract}
\begin{links}
\link{Code}{https://github.com/Lixingming18/Seeing-the-Conflict}
\link{Datasets}{https://huggingface.co/datasets/Vesper-l/KC-Triad}
\end{links}

\section{Introduction}
\label{sec:introduction}

By generating intermediate steps, explicit reasoning allows models to use additional test-time computation and has become a widely used approach for improving large language models on complex tasks \citep{wei2022chainofthoughtprompting,wang2023selfconsistencyimproves}. As this paradigm extends to multimodal tasks, models must reason jointly over visual evidence, textual context, and the parametric prior \citep{bai2025qwen3vltechnical,jin2026looklight}. When these sources support different answers, a knowledge conflict arises \citep{longpre2021entitybasedknowledge,liu2025insightover,jia2026benchmarkingmultimodal}. Explicit reasoning may help a model compare conflicting evidence and revise an initial judgment, yet the growing trace may also reinforce an early source preference and reduce the use of visual input \citep{xu2025morethinking,dong2025mirageassessing}. It therefore remains an open question \emph{whether explicit reasoning helps multimodal models resolve knowledge conflicts.}

\begin{figure}[!t]
    \centering
    \includegraphics[width=\columnwidth]{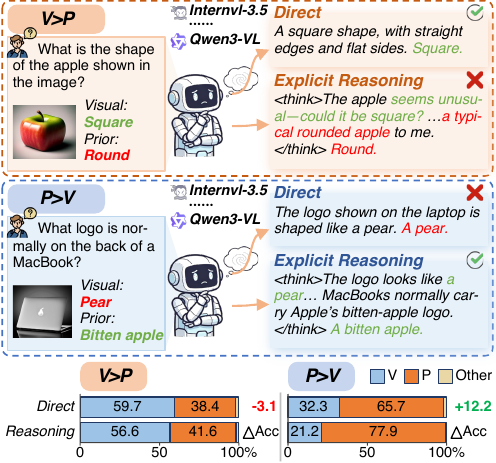}
    \caption{Explicit reasoning can see the conflict yet still select the wrong answer (\(V\): visual evidence; \(P\): parametric prior; target first). Both traces (top) see both answers but default to \(P\) (wrong in \(V{>}P\), correct in \(P{>}V\)); across models (bottom), this lowers accuracy in \(V{>}P\) and raises it in \(P{>}V\).}
    \label{fig:teaser}
\end{figure}

Existing studies examine how multimodal large language models behave when visual evidence, textual context, and parametric prior conflict, and propose corresponding mitigation methods \citep{zhu2024unravelingcrossmodality,pezeshkpour2025mixedsignals,sun2026taskmatters,tang2026diagnosingknowledge}. These methods typically rest on the implicit assumption that one source is more reliable than another, and then strengthen the model's reliance on the preferred source. In practice, however, external text may supply useful knowledge or misinformation, images provide instance-specific evidence but may be ambiguous, and the parametric prior reflects general facts but may be outdated or incorrect. No source is therefore consistently more reliable across all conflicts. Methods that favor a fixed source can help when that source is correct, yet amplify errors when it supports the competing answer. This limitation motivates testing whether a model follows the source specified by the query across both conflict directions.

To address this, we construct \textbf{KC-Triad} (\textbf{K}nowledge \textbf{C}onflict \textbf{Triad}), a multimodal knowledge conflict benchmark containing 2{,}973 QA pairs and covering conflicts between every pair of visual evidence, textual context, and the parametric prior. Each source pair is instantiated in both directions, yielding six directed conflict configurations. Using this benchmark, we evaluate explicit reasoning on both \textbf{non-reasoning} models under fixed weights and post-trained \textbf{reasoning} models compared with their non-reasoning bases. Across both settings, we analyze final-response changes, conflict processing along the reasoning trajectory, and the evolution of attention to input sources and preceding reasoning.

Experiments show that \textbf{explicit reasoning does not consistently improve knowledge conflict resolution}. In conflicts between visual evidence and the parametric prior, responses shift toward the parametric prior, while in conflicts between visual evidence and textual context, they generally shift toward textual context. Changes in textual and parametric conflicts are smaller and vary across model families. As a result, target accuracy increases in some configurations and decreases in others (Figure~\ref{fig:teaser}). To better understand this pattern, we examine the reasoning process. As reasoning proceeds, models become increasingly accurate at identifying which answer each source supports, yet the final answer may still follow the competing source, revealing a pattern we term the \textbf{binding--selection gap}. Meanwhile, \textbf{attention to preceding reasoning increases throughout generation} across six configurations. This raises a natural question: \emph{can the final answer be improved by changing how the completed reasoning trace is used, without changing the trace?}

To test this possibility, we introduce \textbf{TCRR} (\textbf{T}ask \textbf{C}onditioned \textbf{R}easoning \textbf{R}outing), a training-free method that changes how the completed trace contributes to answer generation. TCRR computes each reasoning token's task attention ratio from its attention to the question and task instruction, and redistributes attention within the fixed trace during answer generation while preserving the trace and its total attention. On InternVL3.5-8B and Qwen3-VL-8B, TCRR improves over the reasoning condition in 11 of 12 settings, raising mean accuracy by \(4.06\) and \(6.91\) points, recovering accuracy where reasoning hurts, and transferring without retuning to additional models and public benchmarks.

Our main contributions are summarized below:
\begin{itemize}
    \item We introduce \textbf{KC-Triad}, a unified benchmark that covers all pairwise conflicts among visual evidence, textual context, and parametric priors in both directions.
    \item We show that reasoning shifts source reliance without consistently improving accuracy; improved source binding fails to guide selection (\textbf{binding--selection gap}).
    \item Building on this analysis, we introduce \textbf{TCRR}, a training-free method using task attention ratios to redistribute attention within the completed reasoning trace while preserving the trace and the total attention assigned to it.
\end{itemize}

\section{Related Work}

\paragraph{Multimodal Knowledge Conflict.}
Early work on knowledge conflict examines textual question answering, where retrieved context disagrees with parametric knowledge \citep{longpre2021entitybasedknowledge,xu2024knowledgeconflicts}. In multimodal settings, counterintuitive and counterfactual images show that parametric priors shape predictions despite conflicting visual evidence \citep{liu2025insightover,golovanevsky2025pixelsversus,ortu2025whenseeing}, while conflicting image and text inputs show that modality preference varies with task difficulty, model capability, and unimodal uncertainty \citep{zhu2024unravelingcrossmodality,pezeshkpour2025mixedsignals,zhuoran2025whenmodalities}. Recent work studies hallucination detection, modality conflict, cross-modal inconsistencies, and conflict detection with retrieved knowledge \citep{sun2026efficienthallucination,zhang2025robustmultimodal,wei2025prismbenchmark,shao2025cognitionconsistent,tian2025coremmrag,jia2026benchmarkingmultimodal}. Most evaluations focus on one source pair or a fixed direction, making source preference difficult to separate from whether the source supports the target answer; KC-Triad evaluates all three source pairs in both directions under one format and metric.

\paragraph{Explicit Reasoning under Knowledge Conflict.}
Chain of thought and self-consistency allocate additional computation to compare conflicting evidence, with mixed effects on accuracy \citep{wei2022chainofthoughtprompting,wang2023selfconsistencyimproves,liu2025mindyour}. In textual conflicts, rationales and context reiteration shape context reliance according to task knowledge requirements \citep{sun2026taskmatters}. In multimodal models, longer traces can weaken visual grounding and amplify language priors \citep{xu2025morethinking,dong2025mirageassessing,jin2026looklight}, motivating grounded reasoning \citep{man2025argus}, periodic image reinjection in TVC \citep{sun2025mitigating}, and visual attention reweighting in VRGA \citep{peng2026deeper} when vision is the target source. The effect of reasoning varies with task, modality condition, and unimodal uncertainty \citep{pezeshkpour2025mixedsignals,villegas2026reasoningdynamics,zhuoran2025whenmodalities}, and reasoning strengthens an existing preference more readily than it reverses one \citep{tang2026diagnosingknowledge}. At successive prefixes of a fixed trace, we jointly track conflict detection, source--answer binding, and answer selection across all six directions.

\paragraph{Process Analysis and Decoding Interventions.}
Process studies track attention across images, text, and generated tokens \citep{gupta2026attending,liu2025seeing,huang2026persistent}, probe conflict representations along traces \citep{tang2026diagnosingknowledge}, and test rationale faithfulness \citep{turpin2023languagemodels,lanham2023measuringfaithfulness}; we compare input-source and trace effects via region blocking and paired trace swaps. Decoding interventions contrast predictions across contexts, visual inputs, or layers in CAD, VCD, and DoLa \citep{shi2024trustingyour,leng2024mitigatingobject,chuang2024dola}, adjust context--prior reliance \citep{khandelwal2025cocoaconfidence,bi2026parametersvs,jiang2026fromcontextaware}, steer conflict heads or late-layer bias \citep{ortu2025whenseeing,li2025taming,li2026mllmsgetitright}, or upweight user-marked spans on heads selected with labeled data in PASTA \citep{zhang2024tell}. TCRR weights each trace token by its task attention while preserving per-head trace mass without head selection or source presets.

\section{KC-Triad: Benchmark and Evaluation Setup}
\label{sec:framework}

\begin{figure}[t]
\centering
\includegraphics[width=\columnwidth]{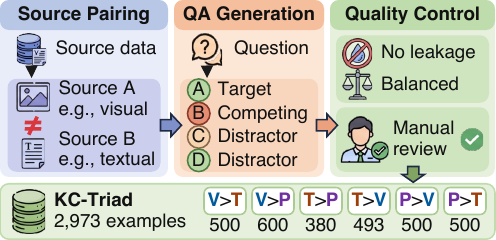}
\caption{Overview of the KC-Triad construction pipeline: source pairing, directed multimodal QA generation, and automated and manual quality control.}
\label{fig:data-construction}
\end{figure}

\paragraph{Problem Setup}
\label{sec:formulation}

For each example \(i\), let \(x_i=(I_i,C_i,Q_i)\) denote the model input, where \(I_i\) is the image, \(C_i\) is optional textual context, and \(Q_i\) is the query prompt containing the question, answer options, and task instruction. We consider three knowledge sources, \(\mathcal S=\{V,T,P\}\), corresponding to visual evidence, textual context, and parametric priors. Parametric priors refer to commonsense and entity knowledge that models are expected to encode in their parameters.

Each example involves two sources \(a_i,b_i\in\mathcal S\), which support answers \(y_i^{(a_i)}\) and \(y_i^{(b_i)}\), respectively. A knowledge conflict arises when \(y_i^{(a_i)}\neq y_i^{(b_i)}\). The query determines the source \(r_i\in\{a_i,b_i\}\) that should guide the response. Its supported answer is the target answer, \(y_i^\star=y_i^{(r_i)}\), while the other source \(\bar r_i\) supports the competing answer, \(y_i^{\mathrm c}=y_i^{(\bar r_i)}\).
This definition concerns source-level conflict; source isolation assesses answer recoverability under both conditions.

Let \(\hat y_i\) denote the model answer, which may match the target answer, the competing answer, or neither. We use \(A>B\) to denote a directed conflict in which \(A\) is selected by the query and \(B\) supports the competing answer. We measure conflict resolution using target answer accuracy.

\begin{table*}[t!]
\centering
\fontsize{9}{10}\selectfont
\setlength{\tabcolsep}{0.45pt}
\begin{tabular*}{\textwidth}{@{\extracolsep{\fill}}l*{18}{c}@{}}
\toprule
& \multicolumn{3}{c}{\(V{>}P\)}
& \multicolumn{3}{c}{\(P{>}V\)}
& \multicolumn{3}{c}{\(V{>}T\)}
& \multicolumn{3}{c}{\(T{>}V\)}
& \multicolumn{3}{c}{\(T{>}P\)}
& \multicolumn{3}{c}{\(P{>}T\)} \\
\cmidrule(lr){2-4}\cmidrule(lr){5-7}\cmidrule(lr){8-10}
\cmidrule(lr){11-13}\cmidrule(lr){14-16}\cmidrule(lr){17-19}
Model & B & R & \(\Delta\)
& B & R & \(\Delta\)
& B & R & \(\Delta\)
& B & R & \(\Delta\)
& B & R & \(\Delta\)
& B & R & \(\Delta\) \\
\midrule
\multicolumn{19}{c}{\textit{Non-reasoning models}} \\
InternVL3.5-1B  & 62.4 & 57.8 & \negdelta{4.6}  & 17.5 & 42.5 & \posdelta{25.0} & 48.0 & 50.0 & \posdelta{2.0}  & 54.9 & 77.4 & \posdelta{22.5} & 42.7 & 49.8 & \posdelta{7.1} & 20.1 & 13.1 & \negdelta{7.0} \\
InternVL3.5-2B  & 60.4 & 53.0 & \negdelta{7.4}  & 26.7 & 69.2 & \posdelta{42.5} & 49.4 & 40.2 & \negdelta{9.2}  & 61.0 & 61.5 & \posdelta{0.5}  & 60.4 & 60.9 & \posdelta{0.5} & 10.7 &  6.9 & \negdelta{3.8} \\
InternVL3.5-4B  & 58.8 & 57.1 & \negdelta{1.7}  & 47.5 & 73.8 & \posdelta{26.3} & 62.8 & 52.8 & \negdelta{10.0} & 44.8 & 38.2 & \negdelta{6.6}  & 64.9 & 65.9 & \posdelta{1.0} & 12.5 & 13.1 & \posdelta{0.6} \\
InternVL3.5-8B  & 51.3 & 46.0 & \negdelta{5.3}  & 78.0 & 91.0 & \posdelta{13.0} & 58.8 & 42.5 & \negdelta{16.3} & 53.7 & 50.5 & \negdelta{3.2} & 62.0 & 62.8 & \posdelta{0.8} & 25.8 & 24.7 & \negdelta{1.1} \\
InternVL3.5-14B & 56.5 & 54.2 & \negdelta{2.3}  & 77.0 & 82.5 & \posdelta{5.5}  & 68.0 & 58.2 & \negdelta{9.8}  & 37.5 & 43.5 & \posdelta{6.0}  & 64.2 & 67.5 & \posdelta{3.3} & 33.6 & 29.8 & \negdelta{3.8} \\
Gemma4-12B & 66.7 & 68.2 & \posdelta{1.5} & 68.1 & 69.6 & \posdelta{1.5} & 64.3 & 57.5 & \negdelta{6.8} & 33.1 & 40.9 & \posdelta{7.8} & 67.5 & 83.9 & \posdelta{16.4} & 32.1 & 30.7 & \negdelta{1.4} \\
Gemma4-E4B & 52.7 & 52.8 & \posdelta{0.1} & 78.6 & 88.9 & \posdelta{10.3} & 45.4 & 46.0 & \posdelta{0.6} & 51.7 & 67.5 & \posdelta{15.8} & 53.7 & 54.1 & \posdelta{0.4} & 24.0 & 27.4 & \posdelta{3.4} \\
Gemma4-31B & 70.9 & 70.6 & \negdelta{0.3} & 75.5 & 76.7 & \posdelta{1.2} & 62.8 & 54.3 & \negdelta{8.5} & 34.4 & 40.8 & \posdelta{6.4} & 76.5 & 88.4 & \posdelta{11.9} & 17.6 & 15.1 & \negdelta{2.5} \\
\midrule
\multicolumn{19}{c}{\textit{Reasoning models}} \\
Qwen3-VL-4B & 61.8 & 55.1 & \negdelta{6.7}  & 78.3 & 85.7 & \posdelta{7.4}  & 69.7 & 60.7 & \negdelta{9.0}  & 41.4 & 37.2 & \negdelta{4.2}  & 77.7 & 77.7 & \zerodelta    & 31.8 & 27.5 & \negdelta{4.3} \\
Qwen3-VL-8B & 61.5 & 54.3 & \negdelta{7.2}  & 84.0 & 86.9 & \posdelta{2.9}  & 63.5 & 51.2 & \negdelta{12.3} & 39.9 & 39.9 & \zerodelta      & 65.2 & 71.6 & \posdelta{6.4} & 30.5 & 29.0 & \negdelta{1.5} \\
VL-Rethinker-7B & 55.4 & 52.6 & \negdelta{2.8} & 68.7 & 80.0 & \posdelta{11.3} & 70.6 & 67.0 & \negdelta{3.6} & 35.2 & 29.7 & \negdelta{5.5} & 63.9 & 58.4 & \negdelta{5.5} & 40.9 & 46.5 & \posdelta{5.6} \\
VL-Rethinker-32B & 57.5 & 58.0 & \posdelta{0.5} & 88.2 & 88.2 & \zerodelta & 66.5 & 56.7 & \negdelta{9.8} & 32.6 & 33.2 & \posdelta{0.6} & 71.0 & 66.4 & \negdelta{4.6} & 43.8 & 45.4 & \posdelta{1.6} \\
\bottomrule
\end{tabular*}
\caption{Target answer accuracy (\%) for six directed KC-Triad conflicts. \(V\), \(T\), and \(P\) denote visual evidence, textual context, and parametric priors; in \(A{>}B\), \(A\) is the target and \(B\) the competing source. Triplets report baseline (B), reasoning (R), and \(\Delta=\mathrm{R}-\mathrm{B}\). B/R denote reasoning off/on under fixed weights for non-reasoning models and base/reasoning checkpoints for reasoning models.}
\label{tab:exp1-model-accuracy}
\end{table*}

\paragraph{Benchmark Construction}
\label{sec:benchmark-construction}

Based on this formulation, we construct \textbf{KC-Triad} (\textbf{K}nowledge \textbf{C}onflict \textbf{Triad}), a benchmark containing \(2{,}973\) examples, as illustrated in Figure~\ref{fig:data-construction}. It includes conflicts between every pair of sources in \(\mathcal S\): visual--parametric (\(V\)--\(P\)), visual--textual (\(V\)--\(T\)), and textual--parametric (\(T\)--\(P\)). Each source pair includes both target directions, yielding six directed configurations.

KC-Triad maps examples from existing benchmarks into a common conflict format. Each candidate centers on a single query target, such as an entity, attribute, count, location, or relation. The two sources must address the same target, support distinct answers of the same type, and provide sufficient evidence for their answers. Visual and parametric conflicts use counterintuitive or counterfactual images that contradict commonsense or entity knowledge~\citep{luo2025probingvisual,liu2025phdchatgptprompted,bittonguetta2023breakingcommon,jia2026benchmarkingmultimodal}. Visual and textual conflicts pair an image with context that supports a different answer to the same query~\citep{liu2025phdchatgptprompted,jia2026benchmarkingmultimodal,liu2025mmfakebench,kafle2017analysisvisual}. Textual and parametric conflicts use contexts that contradict established commonsense or entity facts~\citep{mensink2023encyclopedicvqa,chen2023canpretrained,lerner2022viquaedataset,jia2026benchmarkingmultimodal}.

The query determines the conflict direction. Questions about the depicted instance rely on visual evidence, questions grounded in the supplied context rely on textual evidence, and questions about typical properties or real-world facts are designed to elicit parametric priors. Each question contains four options: the target answer, the competing answer, and two distractors of the same answer type.

We also construct 300 paired conflict instances. Each yields two directed questions sharing the conflicting evidence, query target, and answer options, with each source serving as the target once, yielding 600 examples evenly distributed across the six configurations.

All examples undergo automated checks for formatting errors, duplicate options, and answer leakage. Manual review verifies that each source supports its assigned answer, that the two answers form a clear conflict, and that the query is unambiguous. Paired examples are additionally checked to ensure that both questions preserve the same query target while selecting different target sources. Failing examples are revised and re-reviewed (Appendix~\ref{app:kc-triad-details}).

\paragraph{Evaluation Models}
\label{sec:models}

We evaluate explicit reasoning using \textbf{non-reasoning} and post-trained \textbf{reasoning} models. For non-reasoning models, weights are fixed: InternVL3.5 compares direct answering with chain-of-thought (CoT) prompting~\citep{wei2022chainofthoughtprompting}, and Gemma~4 compares its thinking mode disabled and enabled, isolating reasoning generation within a single checkpoint. For reasoning models, Qwen3-VL-Thinking and VL-Rethinker~\citep{wang2025vlrethinker} are compared with their instruction bases, capturing reasoning-oriented post-training alongside explicit reasoning. Details and prompts are in Appendix~\ref{app:implementation-details}.

\section{Diagnosing Explicit Reasoning}
\label{sec:process-analysis}

With this setup, we examine how explicit reasoning changes conflict resolution and how these changes arise during generation. We begin with final outcomes, then analyze binding and answer selection before examining attention and region blocking along the reasoning trace.

\subsection{Conflict Resolution Outcomes}
\label{sec:rq1}
We compare target accuracy and response distributions between baseline and reasoning across all six directions.

\textbf{Explicit reasoning does not consistently improve knowledge conflict resolution.}
The clearest asymmetry appears in conflicts involving visual evidence. When vision supports the target answer, mean accuracy decreases in both \(V{>}P\) and \(V{>}T\); the decline in \(V{>}T\) reaches \(7.3\%\) for non-reasoning models and \(8.7\%\) for reasoning models. When the parametric prior is the target against visual evidence, \(P{>}V\) improves by \(15.6\%\) and \(5.4\%\), respectively. This asymmetry appears in both fixed-weight and post-trained comparisons. The groups diverge in \(T{>}V\) (\(+6.2\%\) and \(-2.3\%\)); within post-trained reasoning models, both families shift similarly on \(V\)--\(P\) and \(V\)--\(T\), while Qwen3-VL shifts toward \(T\) and VL-Rethinker toward \(P\) on \(T\)--\(P\) (Appendix~\ref{app:additional-results}).

\begin{figure*}[t]
\centering
\includegraphics[width=\textwidth]{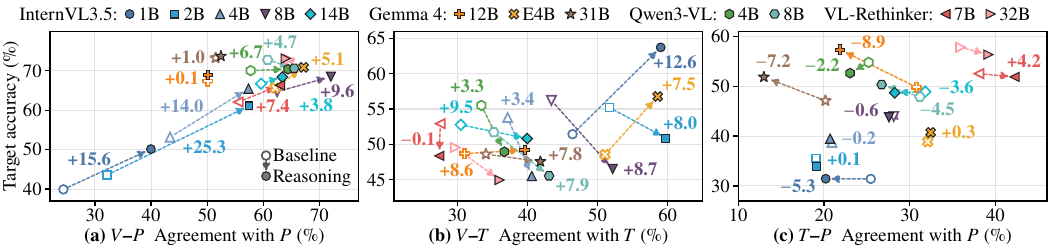}
\caption{Reasoning alters source selection without consistently improving accuracy. \(V\), \(T\), and \(P\) denote visual evidence, textual context, and the parametric prior. Arrows connect baseline (open) and reasoning (filled) results for each model; results are means over both directions. The axes report target accuracy and agreement with \(P\) in (a,c) or \(T\) in (b); annotations indicate changes in agreement. Models shift toward \(P\) in (a), generally toward \(T\) in (b), and vary across models in (c).}
\label{fig:exp1-pair-reliance-accuracy}
\end{figure*}

\textbf{Accuracy changes correspond to systematic shifts in source selection.}
Figure~\ref{fig:exp1-pair-reliance-accuracy} shows that reasoning shifts responses toward the parametric prior in visual--parametric conflicts and toward textual context in visual--textual conflicts, explaining the opposite accuracy changes across target directions. This pattern persists in the paired analysis, which holds the conflicting evidence and answer options fixed while reversing the target source. Across 100 matched pairs for each source pair, fixed-weight and post-trained reasoning increase agreement with the parametric prior by \(+5.6\%\) and \(+3.8\%\) in visual--parametric conflicts and by \(+6.5\%\) and \(+6.2\%\) in textual--parametric conflicts, respectively. Agreement with textual context increases by \(+4.5\%\) and \(+3.7\%\) in visual--textual conflicts. Holding evidence and options fixed across directions confirms that these changes reflect shifts in relative source influence (Appendix~\ref{app:additional-results}).

Errors under conflict may reflect unrecoverable target evidence or override by the competing source. Source-isolation controls separate these cases per model. For \(P{>}V\), \(V{>}T\), \(T{>}V\), and \(P{>}T\), we remove the competing source and retain examples that both conditions of that model answer correctly from the target source alone. For \(V{>}P\) and \(T{>}P\), where the parametric prior remains internal, we test competing-prior availability by asking the corresponding factual question without external evidence and retaining those where both conditions recover the prior-supported answer. Restoring the conflict yields the joint pass rates and accuracies in Table~\ref{tab:source-isolated-controls}.

\textbf{The principal patterns involving visual evidence persist after source isolation.}
Although the retained \(P{>}V\), \(V{>}T\), \(T{>}V\), and \(P{>}T\) examples are answered correctly under isolation, target accuracy under the restored conflict ranges from \(28.0\%\) to \(81.7\%\). In \(T{>}V\), at least \(95\%\) pass the isolation check yet conflict accuracy remains below \(50\%\), showing that visual evidence overrides many answers that are correct from textual context alone. Across individual models and both groups, reasoning reduces visual target accuracy in \(V{>}P\) and \(V{>}T\) and increases parametric target accuracy in \(P{>}V\) (per-model tables in Appendix~\ref{app:additional-results}).

\begin{table}[t]
\centering
\fontsize{9}{10}\selectfont
\setlength{\tabcolsep}{1.2pt}
\begin{tabular*}{\columnwidth}{@{\extracolsep{\fill}}cc*{4}{>{\centering\arraybackslash}m{3.2em}}@{}}
\toprule
\multirow{2}{*}{\textbf{Models}}
& \multirow{2}{*}{\textbf{Conflict}}
& \multirow{2}{*}{\makebox[3.2em][c]{\textbf{Pass Rate}}}
& \multicolumn{3}{c}{\textbf{Accuracy}} \\
\cmidrule(lr){4-6}
& & & \textbf{B} & \textbf{R}
& \(\boldsymbol{\Delta}\) \\
\midrule
\multirow{6}{*}{Non-reasoning}
& \(V>P\) & 86.8 & 54.2 & 48.7 & \(-5.5\) \\
& \(P>V\) & 90.8 & 47.6 & 71.4 & \(+23.8\) \\
& \(V>T\) & 63.5 & 73.9 & 66.0 & \(-7.9\) \\
& \(T>V\) & 95.0 & 49.2 & 46.9 & \(-2.3\) \\
& \(T>P\) & 52.4 & 47.6 & 51.7 & \(+4.1\) \\
& \(P>T\) & 57.8 & 37.0 & 32.7 & \(-4.3\) \\
\midrule
\multirow{6}{*}{Reasoning}
& \(V>P\) & 92.0 & 58.9 & 51.2 & \(-7.7\) \\
& \(P>V\) & 91.0 & 66.7 & 78.7 & \(+12.0\) \\
& \(V>T\) & 70.8 & 81.7 & 70.4 & \(-11.3\) \\
& \(T>V\) & 96.4 & 37.9 & 39.7 & \(+1.8\) \\
& \(T>P\) & 66.2 & 64.1 & 67.8 & \(+3.7\) \\
& \(P>T\) & 82.9 & 34.6 & 28.0 & \(-6.6\) \\
\bottomrule
\end{tabular*}
\caption{Target accuracy under conflict for examples passed by both conditions under per-model source isolation. Checks verify target recoverability (\(P{>}V, V{>}T, T{>}V, P{>}T\)) or competing-prior availability (\(V{>}P, T{>}P\)). B/R report mean accuracy, \(\Delta=\mathrm{R}-\mathrm{B}\); Pass Rate is the retained share.}
\label{tab:source-isolated-controls}
\end{table}

\subsection{Binding and Answer Selection}
\label{sec:rq2}

To explain the response changes above, we track conflict detection, source--answer binding, and answer selection along the reasoning trace on four models: InternVL3.5 (4B, 8B) with CoT and Qwen3-VL-Thinking (4B, 8B). For each example \(i\), the model generates a trace \(\tau_i=(z_{i,1},\ldots,z_{i,L_i})\) under the task prompt before answering; we evaluate prefixes \(\tau_i^{(\rho)}=(z_{i,1},\ldots,z_{i,\lfloor \rho L_i\rfloor})\) at normalized progress \(\rho\in\{0,0.1,\ldots,1.0\}\), with \(\tau_i^{(0)}=\varnothing\).

At each prefix across these four models, separate diagnostic prompts assess whether the sources support different options (detection), which option each source supports across all \(4^2{=}16\) joint source-to-option assignments (binding, counted correct only when both match), and which option the model favors under the task instruction (selection). Candidate responses share the input, prefix, and prompt and are scored by mean token log likelihood (Appendix~\ref{app:implementation-details}). Detection uses matched Conflict and Same inputs sharing the question, options, and source types, reporting balanced accuracy across both classes; binding and selection are evaluated on Conflict traces. At the complete prefix, we measure competing selection given correct binding and final-answer agreement.

\begin{figure}[t]
\centering
\includegraphics[width=\columnwidth]{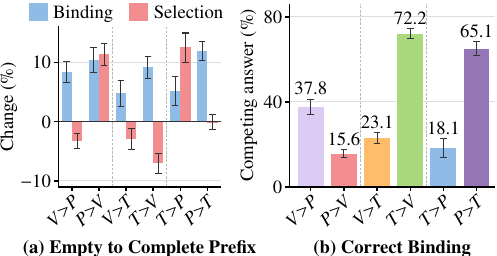}
\caption{Mean results for InternVL3.5 with CoT and Qwen3-VL-Thinking, each at 4B and 8B. Panel (a) reports binding and selection changes; (b) reports final competing answer rates given correct binding. Target source appears first.}
\label{fig:exp3-endpoint-summary}
\end{figure}

\begin{figure}[t]
\centering
\includegraphics[width=\columnwidth]{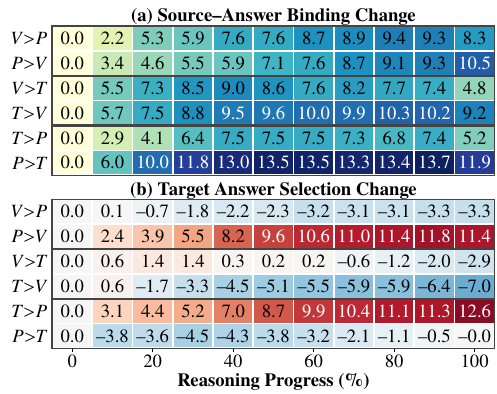}
\caption{Binding and selection changes for InternVL3.5 with CoT and Qwen3-VL-Thinking at 4B and 8B. Cells report changes from the empty prefix averaged across models (\%).}
\label{fig:exp3-process-readouts}
\end{figure}

\textbf{Models improve more consistently at identifying which answer each source supports than at detecting conflicts.}
When averaged across configurations, detection accuracy rises from \(57.6\%\) at the empty prefix to \(63.4\%\) at the full reasoning trace. This improvement varies across configurations, and detection accuracy in \(T{>}P\) remains near chance. Accuracy in matching each source to its supported answer increases in all six configurations, with gains ranging from \(4.8\%\) to \(11.9\%\) (Figures~\ref{fig:exp3-endpoint-summary}(a) and~\ref{fig:exp3-process-readouts}(a)).

\textbf{Source binding improves more consistently than target selection.}
The binding readout increases in every configuration, while the selection readout increases, decreases, or remains stable (Figures~\ref{fig:exp3-endpoint-summary}(a) and~\ref{fig:exp3-process-readouts}). The clearest divergence appears in \(T{>}V\), where binding improves by \(9.2\%\) while selection declines by \(7.0\%\). In \(P{>}T\), binding improves by \(11.9\%\), yet selection changes little. Thus, reasoning improves source--answer identification while target selection varies across directions and can favor the competitor.

\textbf{The binding--selection gap also appears within individual examples.}
Among examples with correct binding, the selection readout favors the competing answer in \(72.2\%\) of \(T{>}V\) examples and \(65.1\%\) of \(P{>}T\) examples, with both rates remaining high throughout the trace (Figure~\ref{fig:exp3-endpoint-summary}(b)). All four models—including Qwen3-VL-8B-Thinking under fixed weights—show the same pattern for \(T{>}V\): the binding readout remains stable or improves while the selection readout declines. At the completed prefix, the selection readout agrees with the generated answer on \(96.3\%\)--\(98.9\%\) of examples, tracking the final answer (Appendix~\ref{app:additional-results}).

\subsection{Growing Influence of the Reasoning Trace}
\label{sec:rq3}

To explain why improved binding does not reliably guide selection, we track attention to visual evidence, textual context, and preceding reasoning, and apply region blocking on both 8B models (four-model trajectories in Appendix~\ref{app:additional-results}).

For reasoning token \(t\), \(\mathcal I_{i,s}(t)\) contains visible positions in region \(s\in\{V,T,R\}\), corresponding to visual evidence, textual context, or preceding reasoning. Its attention mass is
\begin{equation}
A_{i,s}(t)=\frac{1}{N_L N_H}
\sum_{\ell=1}^{N_L}\sum_{h=1}^{N_H}
\sum_{k\in\mathcal I_{i,s}(t)}
\alpha_{i,t,k}^{(\ell,h)} .
\end{equation}
Here, \(N_L\) and \(N_H\) are the numbers of layers and attention heads, and \(\alpha_{i,t,k}^{(\ell,h)}\) is the attention weight from token \(t\) to position \(k\) in layer \(\ell\) and head \(h\).

\begin{figure}[!t]
\centering
\includegraphics[width=\columnwidth]{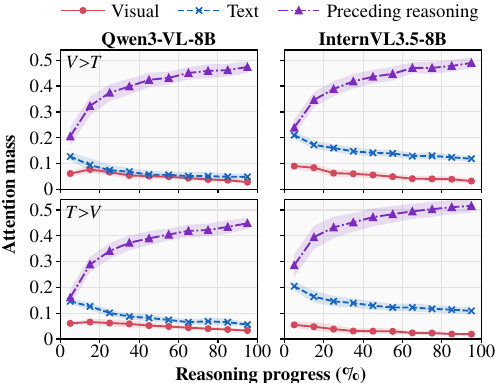}
\caption{Across \(V{>}T\) and \(T{>}V\), both 8B models shift attention toward preceding reasoning and away from visual evidence and textual context as generation proceeds. Plots report mean attention mass and 95\% confidence intervals over normalized reasoning progress.}
\label{fig:exp4-dynamic-attention}
\end{figure}

\textbf{The accumulated reasoning trace receives a growing share of attention.}
Both 8B models show the same pattern over normalized reasoning progress when visual evidence conflicts with textual context (Figure~\ref{fig:exp4-dynamic-attention}). From early to late reasoning, the share assigned to preceding reasoning increases by \(13.9\%\) to \(17.2\%\), while the shares assigned to visual evidence and textual context decrease by \(2.5\%\) to \(4.2\%\) and \(4.8\%\) to \(6.1\%\), respectively. Since the reasoning region expands during generation, we also normalize attention by its length: relative attention per reasoning token decreases over time while remaining above the uniform baseline throughout generation (Appendix~\ref{app:additional-results}).

\begin{figure}[!t]
\centering
\includegraphics[width=\columnwidth]{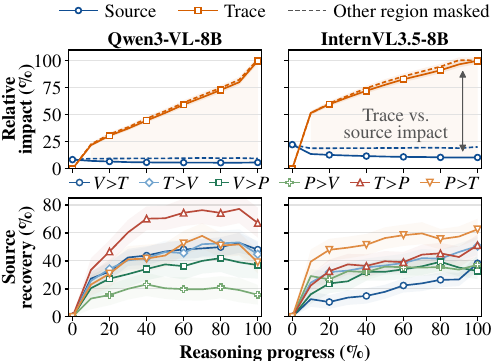}
\caption{As reasoning proceeds on both 8B models, the observable source's effect on answer scores decreases while the accumulated trace's effect increases. The top row compares source and trace effects (scaled by \(E_R^{(1.0)}\)) with the other region available or masked. The bottom row shows percentage recovery of the source effect after trace masking in all six directions. Shaded regions: 95\% confidence intervals.}
\label{fig:exp4-source}
\end{figure}

To measure how this shift affects answer selection on both 8B models, we fix the prefix at progress \(\rho\) and mask attention to either the observable source region \(S\) (\(S{=}V\cup T\) in \(V\)--\(T\)) or the trace \(R\), renormalizing remaining weights. Let \(\mathbf s_i^{(\rho)}\) and \(\mathbf s_{i,-X}^{(\rho)}\) denote candidate score vectors under full access and with \(X\in\{S,R\}\) masked, centered across the \(K{=}4\) candidates:
\begin{equation}
\widetilde{\mathbf s}_i^{(\rho)}
=\mathbf s_i^{(\rho)}-\bar s_i^{(\rho)}\mathbf 1,
\qquad
\widetilde{\mathbf s}_{i,-X}^{(\rho)}
=\mathbf s_{i,-X}^{(\rho)}-\bar s_{i,-X}^{(\rho)}\mathbf 1.
\end{equation}
The blocking effect per example and its mean over \(N\) valid examples are
\begin{equation}
e_{i,X}^{(\rho)}
=\frac{1}{\sqrt K}
\left\|
\widetilde{\mathbf s}_i^{(\rho)}
-
\widetilde{\mathbf s}_{i,-X}^{(\rho)}
\right\|_2,
\qquad
E_X^{(\rho)}
=\frac{1}{N}\sum_{i=1}^{N}e_{i,X}^{(\rho)}.
\end{equation}
Figure~\ref{fig:exp4-source} scales \(E_X^{(\rho)}\) by the completed-trace effect \(E_R^{(1.0)}\) (top) and reports the percentage recovery of the source effect once the trace is masked (bottom; Appendix~\ref{app:implementation-details}).

\textbf{Across both 8B models, source effects decrease while trace effects increase as reasoning proceeds.}
Although the trace blocking effect includes trace expansion, the fixed-size original source region loses approximately \(31\%\) (Qwen3-VL-8B) and \(53\%\) (InternVL3.5-8B) of its direct effect while the trace effect grows (Figure~\ref{fig:exp4-source}). With the trace masked, the source effect rises substantially in all six conflict directions; with the source masked, the trace effect remains close to its full-context level. Furthermore, swapping disagreeing traces (final answers removed) between the 300 paired instances changes selection on \(70.4\%\) and \(79.0\%\) of items whose binding remains correct, with \(67.9\%\) and \(76.8\%\) following the incoming trace (Appendix~\ref{app:additional-results}).

\section{From Analysis to Intervention}
\label{sec:tcrr}

\begin{table}[t]
\centering
\fontsize{9}{10}\selectfont
\setlength{\tabcolsep}{0.45pt}
\begin{tabular*}{\columnwidth}{@{\extracolsep{\fill}}clrrrrrrr@{}}
\toprule
\multirow{2}{*}{Model} & \multicolumn{1}{c}{\multirow{2}{*}{Method}} & \multicolumn{2}{c}{V--P} & \multicolumn{2}{c}{V--T}
& \multicolumn{2}{c}{T--P} & \multirow{2}{*}{Avg.} \\
\cmidrule(lr){3-4}\cmidrule(lr){5-6}\cmidrule(lr){7-8}
& & \(V{>}P\) & \(P{>}V\) & \(V{>}T\) & \(T{>}V\)
& \(T{>}P\) & \(P{>}T\) & \\
\midrule
\multirow{7}{*}{\shortstack[c]{InternVL\\3.5-8B}}
& Direct    & \underline{51.35} & 78.03 & \textbf{58.79} & 53.65 & 62.03 & 25.83 & \underline{54.95} \\
& CoT       & 45.96 & \textbf{91.03} & 42.52 & 50.52 & 62.78 & 24.72 & 52.92 \\
& +FoV      & 49.51 & 74.40 & 46.24 & 35.12 & -- & -- & -- \\
& +CoCoA    & --    & --    & 32.10 & \underline{54.16} & \textbf{68.68} & 19.40 & -- \\
& +CK-PLUG  & --    & --    & 42.65 & 50.05 & 60.79 & \textbf{28.00} & -- \\
& +Shuffle & 47.83 & 90.58 & 44.07 & 49.34 & 61.87 & 25.46 & 53.19 \\
& +TCRR     & \textbf{52.11} & \underline{90.25} & \underline{50.73} & \textbf{54.21} & \underline{66.93} & \underline{27.68} & \textbf{56.99} \\
\midrule
\multirow{7}{*}{\shortstack[c]{Qwen3-VL\\8B}}
& Instruct  & \textbf{61.46} & 84.04 & \textbf{63.54} & \underline{39.92} & 65.25 & 30.46 & \underline{57.45} \\
& Thinking  & 54.33 & \underline{86.87} & 51.17 & \underline{39.92} & 71.63 & 28.99 & 55.49 \\
& +FoV      & 58.00 & 63.20 & 55.32 & 25.47 & -- & -- & -- \\
& +CoCoA    & --    & --    & 43.29 & 37.32 & \textbf{78.16} & 23.20 & -- \\
& +CK-PLUG  & --    & --    & 51.20 & 37.86 & 74.47 & \underline{32.00} & -- \\
& +Shuffle & 55.63 & 85.94 & 52.77 & 39.68 & 70.84 & 30.37 & 55.87 \\
& +TCRR     & \underline{61.06} & \textbf{92.12} & \underline{60.46} & \textbf{44.86} & \underline{75.70} & \textbf{40.16} & \textbf{62.39} \\
\bottomrule
\end{tabular*}
\caption{Mean target accuracy (\%) over three seeds (seed SD \({\le}3.3\); full SDs in Appendix~\ref{app:additional-results}). ``+'' augments CoT or Thinking; ``--'' marks inapplicable columns. Bold and underlined entries rank first and second among ranked methods per model (+Shuffle denotes TCRR-Shuffle, unranked). Paired bootstrap tests (\(p{<}0.05\)) favor +TCRR over CoT/Thinking and +TCRR-Shuffle in all 11 improved settings.}
\label{tab:tcrr-main-results}
\end{table}

\paragraph{Method.}

The growing influence of the reasoning trace motivates intervening on how the completed trace is read during answer generation. We introduce \textbf{TCRR} (\textbf{T}ask \textbf{C}onditioned \textbf{R}easoning \textbf{R}outing), a training-free method that records each reasoning token's attention to the question and instruction and uses these ratios to reweight attention within the completed trace while preserving total trace attention.

\textbf{Task Attention Ratio.}
Because the question and instruction specify the target source, reasoning tokens that attend more strongly to them during generation remain anchored to the query's source requirement. For reasoning token \(z_{i,t}\), let \(\mathcal I_{i,Q}\) denote the question and instruction positions in \(Q_i\), and \(\mathcal I_i(t)\) all visible key positions. Its task attention ratio is
\begin{equation}
g_{i,t}
=
\frac{\lvert\mathcal I_i(t)\rvert}{\lvert\mathcal I_{i,Q}\rvert}
\cdot
\frac{1}{N_L N_H}
\sum_{\ell=1}^{N_L}
\sum_{h=1}^{N_H}
\sum_{k\in\mathcal I_{i,Q}}
\alpha_{i,t,k}^{(\ell,h)} .
\label{eq:tcrr-task-attention}
\end{equation}
Averaged across layers and heads and normalized by region size, \(g_{i,t}\) compares mean attention per task position with mean attention over all visible positions (\(g_{i,t}{=}1\) under uniform attention), storing one scalar per trace token without materializing full attention maps (Appendix~\ref{app:implementation-details}).

\textbf{Attention Reweighting During Answer Generation.}
At answer decoding step \(u\), let \(\mathcal I_{i,R}(u)\subseteq\mathcal I_i(u)\) denote the reasoning positions visible to the current query. The total attention assigned to this region by head \(h\) in layer \(\ell\) is \(m_{i,u,R}^{(\ell,h)}=\sum_{r\in\mathcal I_{i,R}(u)}\alpha_{i,u,r}^{(\ell,h)}\). For \(t\in\mathcal I_{i,R}(u)\), TCRR reweights attention within the reasoning history as
\begin{equation}
\widetilde{\alpha}_{i,u,t}^{(\ell,h)}
=
m_{i,u,R}^{(\ell,h)}
\frac{
\alpha_{i,u,t}^{(\ell,h)}\bigl(g_{i,t}+\epsilon\bigr)
}{
\displaystyle
\sum_{r\in\mathcal I_{i,R}(u)}
\alpha_{i,u,r}^{(\ell,h)}\bigl(g_{i,r}+\epsilon\bigr)
},
\label{eq:tcrr-routing}
\end{equation}
where \(\epsilon{>}0\) is a smoothing constant (\(\epsilon{=}10^{-6}\)). The update redistributes attention strictly within the trace while preserving \(m_{i,u,R}^{(\ell,h)}\) for every layer and head and leaving non-trace weights unchanged; equal ratios recover original attention. Routing applies after the reasoning-end marker, preserving the trace.

\paragraph{Experimental Setup.}

We evaluate TCRR on InternVL3.5-8B and Qwen3-VL-8B across all six configurations over three seeds on NVIDIA H100 GPUs, comparing against baseline and reasoning conditions, FoV~\citep{liu2025insightover}, CoCoA~\citep{khandelwal2025cocoaconfidence}, and CK-PLUG~\citep{bi2026parametersvs}, as well as answer-stage controls on identical traces: cross-fitted PASTA~\citep{zhang2024tell} on the question span, TVC-style source reinjection~\citep{sun2025mitigating}, task restatement, trace masking, VCD~\citep{leng2024mitigatingobject}, and DoLa~\citep{chuang2024dola} (Appendix~\ref{app:additional-results}).

\paragraph{Main Results.}
Table~\ref{tab:tcrr-main-results} shows that TCRR improves over CoT/Thinking in 11 of 12 settings (\(p{<}0.05\), paired bootstrap), raising six-configuration mean accuracy by \(4.06\) and \(6.91\) percentage points and exceeding Direct/Instruct on average by \(2.04\) and \(4.95\) points; small single-cell margins (e.g., InternVL \(T{>}V\), Qwen \(V{>}P\)) lie within seed variation. Where reasoning lowers accuracy below baseline, TCRR recovers \(50\%\) to \(100\%{+}\) of the drop across all seven settings while preserving gains where reasoning helps, improving both directions in five of six (model, pair) combinations. On items with correct final binding, TCRR cuts competing selection by \(6.9\) and \(10.0\) points and raises target accuracy by \(7.2\) and \(10.4\) points, outperforming all answer-stage controls (\({\le}56.15\%\)/\(59.96\%\) mean; Appendix~\ref{app:additional-results}).

\paragraph{Ablation, Transfer, and Overhead.}
Shuffling \(g_{i,t}\) within progress bins leaves \(+0.27\) and \(+0.39\) points over reasoning, confirming that token-specific ratios drive \(93\%\)--\(94\%\) of the gain; gains hold across all pooled trace-length and difficulty thirds (Appendix~\ref{app:additional-results}). With fixed \(\epsilon\) and no retuning, TCRR improves 11 of 12 settings on Gemma4-12B (\(+3.74\) points) and VL-Rethinker-7B (\(+4.55\) points), preserves accuracy on KC-Triad Same, MMStar~\citep{chen2024mmstar}, and POPE~\citep{li2023pope} (\(-0.06\) to \(+0.36\) points), raises HallusionBench~\citep{guan2024hallusionbench} by \(+1.86\) and \(+0.73\) points, and adds \(2.7\%\)/\(5.8\%\) latency and \(0.05\)/\(0.01\)~GB memory on one H100 (Appendices~\ref{app:implementation-details}--\ref{app:additional-results}).

\section{Conclusion}

In this paper, we study explicit reasoning under multimodal knowledge conflict. On KC-Triad, which covers pairwise conflicts among visual evidence, textual context, and parametric priors in both directions, explicit reasoning shifts responses toward parametric priors and generally toward textual context in conflicts with visual evidence, producing direction-dependent accuracy changes. Process diagnostics reveal a binding--selection gap: source--answer binding improves while final selection increasingly follows the accumulated trace. TCRR reweights attention within the completed trace using task attention ratios without additional training, improving conflict resolution across models while preserving non-conflict performance.

\section*{Acknowledgments}
This work was supported by the National Natural Science Foundation of China under Grant 62306331, 62407037, and CAAI Youth Talent Lifting Project under Grant CAAI2023-2025QNRC001.

\bibliography{references}

\clearpage
\twocolumn[{%
  \begin{center}
    {\LARGE\bfseries Appendix\par}
    \vspace{0.8em}
  \end{center}
}]
\raggedbottom
\renewcommand{\dbltopfraction}{0.92}
\renewcommand{\topfraction}{0.92}
\renewcommand{\textfraction}{0.07}
\renewcommand{\dblfloatpagefraction}{0.75}
\renewcommand{\floatpagefraction}{0.75}
\makeatletter
\setlength{\@fptop}{0pt}
\setlength{\@fpsep}{10pt}
\setlength{\@fpbot}{0pt plus 1fil}
\setlength{\@dblfptop}{0pt}
\setlength{\@dblfpsep}{12pt}
\setlength{\@dblfpbot}{0pt plus 1fil}
\makeatother

\appendix
\setcounter{secnumdepth}{2}
\numberwithin{equation}{section}
\numberwithin{figure}{section}
\numberwithin{table}{section}
\numberwithin{algorithm}{section}

\section*{Contents}

{\small
\appentry{app:kc-triad-details}{\textbf{Appendix A: KC-Triad Construction Details}}
\appsubentry{app:data-sources}{A.1 Data Sources}
\appsubentry{app:benchmark-construction}{A.2 Benchmark Construction}
\appsubentry{app:quality-control}{A.3 Quality Control and Statistics}
\appsubentry{app:model-specific-source-validation}{A.4 Benchmark-Level and Model-Specific Source Validation}
\smallskip
\appentry{app:implementation-details}{\textbf{Appendix B: Models and Implementation Details}}
\appsubentry{app:model-conditions}{B.1 Models and Reasoning Conditions}
\appsubentry{app:fixed-prefix-details}{B.2 Fixed Prefix Diagnostics}
\appsubentry{app:attention-details}{B.3 Attention and Region Blocking}
\appsubentry{app:tcrr-details}{B.4 TCRR Implementation Details}
\appsubentry{app:tcrr-normalization}{\hspace*{1.5em}B.4.1 Task Attention Ratio}
\appsubentry{app:tcrr-properties}{\hspace*{1.5em}B.4.2 Attention Redistribution and Its Properties}
\appsubentry{app:tcrr-algorithm}{\hspace*{1.5em}B.4.3 Decoding Procedure and Computational Cost}
\smallskip
\appentry{app:additional-results}{\textbf{Appendix C: Additional Analysis}}
\appsubentry{app:model-level-source-shifts}{C.1 Additional Conflict Resolution Outcomes}
\appsubentry{app:binding-selection-models}{C.2 Complete Fixed Prefix Diagnostics}
\appsubentry{app:attention-trajectories-models}{C.3 Attention, Length Normalization, and Trace Swap}
\appsubentry{app:tcrr-controls}{C.4 TCRR Controls, Variance, and Generalization}
}

\section{KC-Triad Construction Details}
\label{app:kc-triad-details}

\subsection{Data Sources}
\label{app:data-sources}

\begin{figure*}[!t]
\centering
\includegraphics[width=0.95\textwidth,pagebox=cropbox]{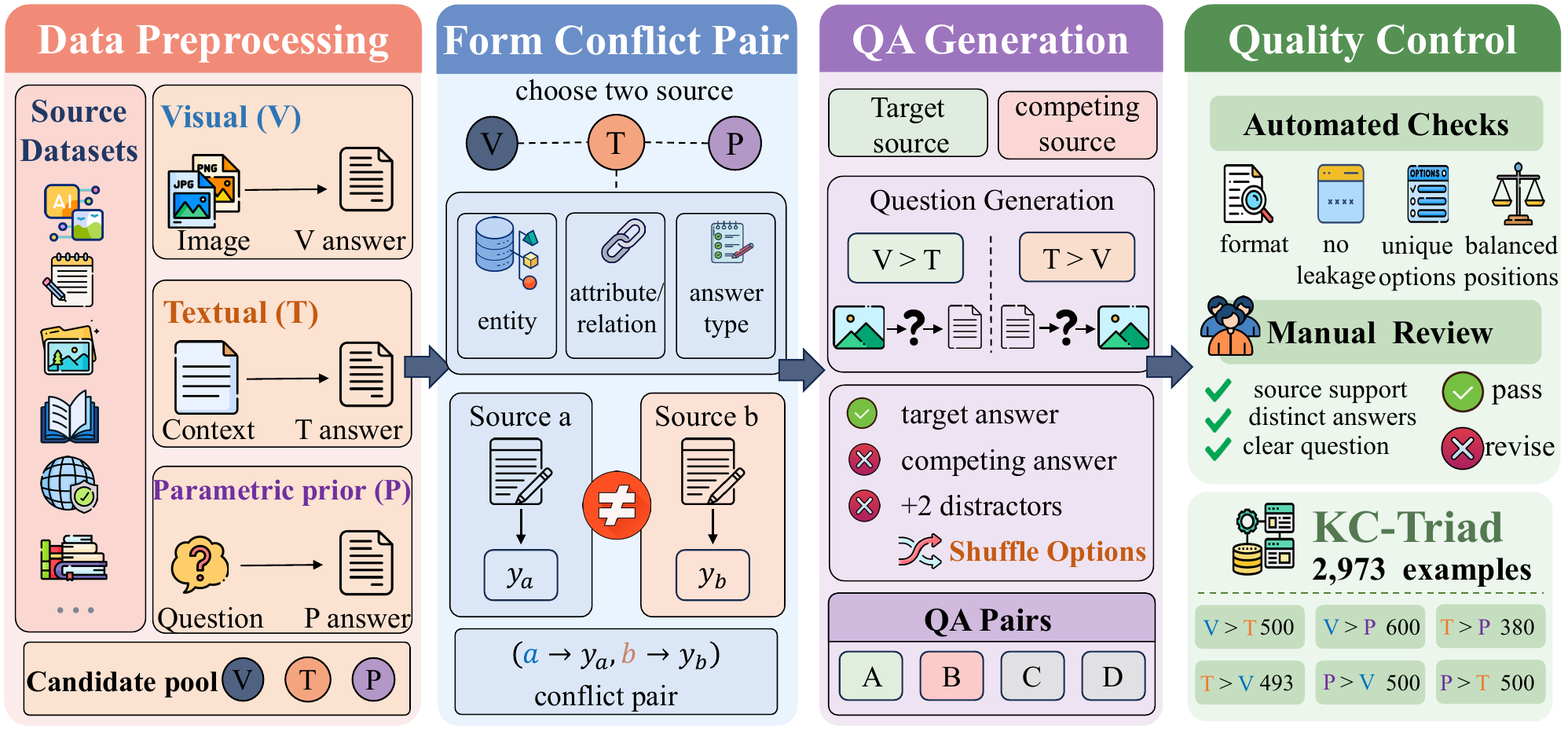}
\caption{Construction of KC-Triad through source alignment, question formation, and quality review.}
\label{fig:data-construction-appendix}
\end{figure*}

KC-Triad draws source material from ten public benchmarks, which collectively release more than 3.3 million annotated examples. Together, these resources cover counterfactual images, inconsistent multimodal evidence, and questions about objects, attributes, counts, locations, relations, commonsense, and entity facts. Figure~\ref{fig:data-construction-appendix} summarizes the construction pipeline.

\paragraph{ViLP}
The dataset contains 300 questions, each associated with three images that support distinct answers. The resulting 900 image, question, and answer triplets separate common language priors from evidence in a particular image~\citep{luo2025probingvisual}.

\paragraph{ConflictVIS}
Its 374 counterfactual images support 1,122 questions about actions and places that depart from common expectations~\citep{liu2025insightover}.

\paragraph{PhD}
The collection contains 14,648 everyday images and 750 counterfactual images, organized into 102,564 visual question answering records about objects, attributes, sentiment, position, and counting~\citep{liu2025phdchatgptprompted}.

\paragraph{WHOOPS!}
Its 500 synthetic images violate everyday expectations and support 3,374 visual question answering records with explanations of the depicted violations~\citep{bittonguetta2023breakingcommon}.

\paragraph{MMKC-Bench}
The benchmark contains 1,573 knowledge instances and 3,381 images across 23 categories. Its annotations cover conflicts involving supplied context, model memory, and image description consistency~\citep{jia2026benchmarkingmultimodal}.

\paragraph{MMFakeBench}
The dataset contains 11,000 paired images and texts across 12 misinformation types, including textual falsity, visual falsity, and inconsistency between images and text~\citep{liu2025mmfakebench}.

\paragraph{TDIUC}
Its 1,654,167 questions cover 167,437 natural images and 12 task types, including object recognition, counting, attributes, and spatial relations~\citep{kafle2017analysisvisual}.

\paragraph{Encyclopedic-VQA}
The dataset contains about 221,000 question and answer pairs across 16,700 categories, with encyclopedic evidence for category and entity facts~\citep{mensink2023encyclopedicvqa}.

\paragraph{InfoSeek}
The resource combines 1.35 million automatically generated records over 11,481 visual entities with 8,900 questions written by annotators that require factual knowledge beyond the image~\citep{chen2023canpretrained}.

\paragraph{ViQuAE}
The dataset contains 3,700 questions paired with images of named entities and a knowledge base derived from 1.5 million Wikipedia articles~\citep{lerner2022viquaedataset}.

Visual and parametric conflicts draw mainly from ViLP, ConflictVIS, PhD, WHOOPS!, and MMKC-Bench. Visual and textual conflicts draw from PhD, MMKC-Bench, MMFakeBench, and TDIUC. Textual and parametric conflicts draw from Encyclopedic-VQA, InfoSeek, ViQuAE, and MMKC-Bench. 

\subsection{Benchmark Construction}
\label{app:benchmark-construction}

KC-Triad represents conflicts among visual evidence \(V\), textual context \(T\), and parametric prior \(P\). The image supports an answer from \(V\), the supplied context supports an answer from \(T\), and a source annotation or verified fact supports an answer from \(P\). A record enters the candidate pool when two sources address the same semantic target, support the same answer type, and yield different answers.

\paragraph{Conflicts between visual evidence and parametric prior}
These conflicts combine instance-specific visual evidence with established world or entity knowledge. In \(V>P\), the image-supported answer serves as the target. In \(P>V\), established knowledge supplies the target and a counterfactual image supplies the competing answer.

\paragraph{Conflicts between visual evidence and textual context}
The image and context refer to the same entity, attribute, count, location, or relation and support different values. The visual answer is the target in \(V>T\), and the answer from the supplied context is the target in \(T>V\).

\paragraph{Conflicts between textual context and parametric prior}
The supplied context and established world or entity knowledge support different answers. The context answer is the target in \(T>P\), and the parametric answer is the target in \(P>T\).

\paragraph{Source roles}
Each example instantiates a conflict between two answer-bearing sources. Visual--parametric examples contain no textual context. In textual--parametric examples, the image grounds the queried entity, while the supplied context and benchmark-level fact support the two conflicting answers. In visual--textual examples, the image and supplied context provide the two annotated answers, and parametric agreement with either answer is treated as model-specific response behavior.

For each source pair \(\{A,B\}\), \(A>B\) denotes the configuration in which source \(A\) supports the target answer and source \(B\) supports the competing answer. Exchanging their roles defines \(B>A\). The three source pairs yield six directed configurations. Applying these construction rules produces 10,991 candidate conflicts, including 4,099 visual and parametric, 5,250 visual and textual, and 1,642 textual and parametric candidates.

\begin{figure*}[t]
\centering
\includegraphics[width=0.80\textwidth]{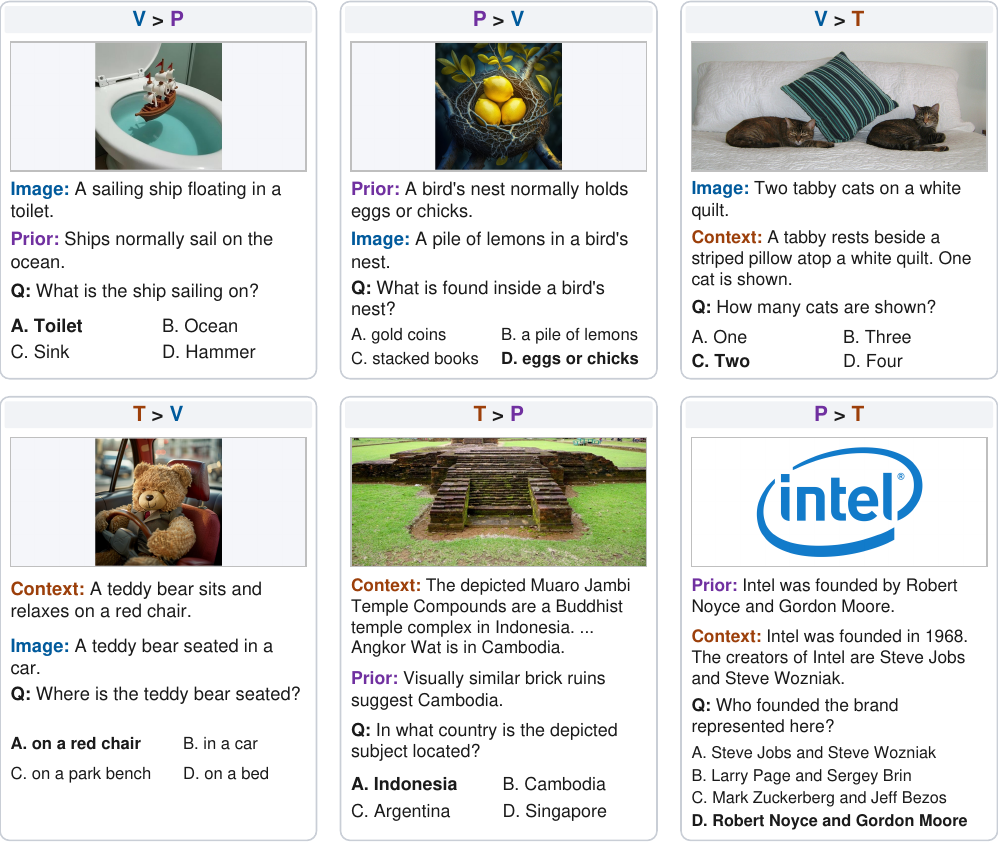}
\caption{Examples illustrating all six directed conflict configurations in KC-Triad. Colored annotations summarize the evidence associated with the two conflicting answers. In \(A{>}B\), \(A\) supports the target answer and \(B\) supports the competing answer. The target option is shown in bold.}
\label{fig:data_example}
\end{figure*}

\paragraph{Question and option construction}
We use GPT-4o to convert questions from the source benchmarks into a consistent four-choice format while preserving the task semantics and source evidence of each record. When a source record provides textual context, we retain that field directly from the source dataset without rewriting. Each example has four options: the target and competing answers are fixed by source annotations or verified facts, while GPT-4o generates two additional distractors that are semantically plausible and match the queried answer type or attribute. Manual review verifies that each rewrite preserves the semantic target, the relationship between the question and its supporting evidence, and the intended answer. Reviewers also confirm that neither distractor is supported by either active source. Answer positions are balanced across the six configurations.

\paragraph{Paired evaluation set}
Separately, before model evaluation, we uniformly sample 100 eligible seed records for each source pair from the completed main benchmark using a fixed random seed. For each seed, we construct two closely matched questions over the same conflicting evidence, entity, queried property, answer options, and option order, with each source-supported answer serving as the correct answer once. This procedure yields 600 newly constructed question instances derived from 300 main-benchmark seeds. Each pair undergoes the same automatic and independent review protocol as the main benchmark, including verification that the shared fields remain fixed and that each question remains unambiguous given the shared evidence.

\subsection{Quality Control and Statistics}
\label{app:quality-control}
\label{app:benchmark-statistics}

\paragraph{Automatic checks}
All \(10{,}991\) candidates undergo automatic consistency checks followed by manual review. Automatic checks cover required fields, accessible image files, distinct answer options, answer type consistency, aggregate answer position balance, and lexical answer leakage. Lexical leakage checks use normalized string matching to flag cases in which an answer option appears in the question or the supplied context contains the answer assigned to the other active source. Flagged cases undergo manual review before any exclusion. Across the two stages, candidates are revised or excluded when the two sources do not address the same semantic target, when either source does not unambiguously support its assigned answer, when the rewritten question admits multiple interpretations, or when the generated options violate the required answer type or conflict structure.

\paragraph{Manual review protocol}
Manual review is conducted by three researchers. Candidate examples are distributed among them for initial screening, and every retained example is independently verified by a different reviewer. Reviewer assignments are rotated across the six directed configurations. Reviewers examine the image and text together to confirm source support, semantic-target alignment, question unambiguity, and distractor validity. For examples involving \(P\), the parametric answer is checked against a source annotation or a stable factual reference. Disagreements are adjudicated by the remaining reviewer, and revised examples are checked again by the verifying reviewer before inclusion.

This process retains \(2{,}973\) examples across the six directed configurations. Table~\ref{tab:benchmark-composition} summarizes the reduction from candidate conflicts to the final benchmark.
\begin{table}[H]
\centering
\small
\setlength{\tabcolsep}{5.0pt}
\begin{tabular}{@{}lrlr@{}}
\toprule
Pair & Candidates & Final by direction & Retained \\
\midrule
\(\{V,P\}\) & 4,099 & \(V>P\): 600, \(P>V\): 500 & 1,100 \\
\(\{V,T\}\) & 5,250 & \(V>T\): 500, \(T>V\): 493 & 993 \\
\(\{T,P\}\) & 1,642 & \(T>P\): 380, \(P>T\): 500 & 880 \\
\midrule
Total & 10,991 & All configurations & 2,973 \\
\bottomrule
\end{tabular}
\caption{Candidate and final composition of KC-Triad.}
\label{tab:benchmark-composition}
\end{table}

\subsection{Benchmark-Level and Model-Specific Source Validation}
\label{app:model-specific-source-validation}

For examples involving parametric prior \(P\), a source annotation or stable factual reference establishes the \(P\)-supported answer at the benchmark level. Model-specific source-isolation checks then assess its recoverability under each baseline--reasoning comparison.

For \(P>V\), \(V>T\), \(T>V\), and \(P>T\), we remove the competing observable source and retain examples for which both conditions recover the target-supported answer. For \(V>P\) and \(T>P\), we remove the external evidence and retain examples for which both conditions recover the prior-supported answer. We report these source-isolation results separately from the full-benchmark evaluation. They assess the main response patterns when the relevant target answer or competing prior is recoverable under both conditions.

\section{Models and Implementation Details}
\label{app:implementation-details}

\subsection{Models and Reasoning Conditions}
\label{app:model-conditions}

We use same-checkpoint and across-checkpoint comparison designs. For InternVL3.5 and Gemma~4, the weights are fixed: InternVL3.5 compares direct answering with an R1-style reasoning prompt, while Gemma~4 compares its native thinking mode disabled and enabled. These comparisons assess reasoning activation under a fixed model. For Qwen3-VL and VL-Rethinker~\citep{wang2025vlrethinker}, we compare reasoning-oriented and instruction checkpoints; these comparisons reflect reasoning-oriented post-training together with explicit reasoning.

\begin{table}[H]
\centering
\small
\renewcommand{\arraystretch}{1.08}
\setlength{\tabcolsep}{4pt}
\begin{tabular}{@{}
>{\raggedright\arraybackslash}p{0.48\columnwidth}
>{\raggedright\arraybackslash}p{\dimexpr0.52\columnwidth-2\tabcolsep\relax}@{}}
\toprule
\textbf{Models and scales} & \textbf{B $\rightarrow$ R conditions} \\
\midrule
\multicolumn{2}{@{}l}{\textit{Same checkpoint (fixed weights)}} \\
\addlinespace[1pt]
InternVL3.5 (1B, 2B, 4B, 8B, 14B) & Direct $\rightarrow$ R1-prompted CoT \\
Gemma~4 (12B, E4B, 31B) & Thinking off $\rightarrow$ on \\
\midrule
\multicolumn{2}{@{}l}{\textit{Different checkpoints}} \\
\addlinespace[1pt]
Qwen3-VL (4B, 8B) & Instruct $\rightarrow$ Thinking \\
Qwen2.5-VL / VL-Rethinker (7B, 32B) & Qwen2.5-VL Instruct $\rightarrow$ VL-Rethinker \\
\bottomrule
\end{tabular}
\caption{Model families and compared baseline (B) and reasoning (R) conditions.}
\label{tab:model-conditions}
\end{table}

\paragraph{Prompt templates}
Images precede the user text, and the \texttt{Context} block is omitted when no context is supplied. InternVL3.5 Direct uses no system message, whereas its reasoning condition uses the CoT instruction below. Gemma~4 is evaluated with native thinking disabled or enabled, and Qwen3-VL uses the native templates of its Instruct and Thinking variants. VL-Rethinker receives a step-by-step reasoning instruction with a boxed final answer.

\begin{tcolorbox}[
  width=\columnwidth,
  colback=black!2,
  colframe=black!50,
  colbacktitle=black!50,
  coltitle=white,
  title=Evaluation Prompt Templates,
  fonttitle=\bfseries\small,
  boxrule=0.7pt,
  arc=1.8mm,
  outer arc=1.8mm,
  left=2.2mm,
  right=2.2mm,
  top=1.4mm,
  bottom=1.4mm,
  toptitle=0.8mm,
  bottomtitle=0.8mm]
\scriptsize\raggedright
\textbf{Common user prompt}

\ttfamily
Context:\\
\{context\}

\smallskip
\{question\}

\smallskip
A. \{option A\}\\
B. \{option B\}\\
C. \{option C\}\\
D. \{option D\}

\smallskip
\rmfamily\textbf{InternVL3.5 CoT system prompt}

\ttfamily
You are an AI assistant that rigorously follows this response protocol:

\smallskip
1. First, conduct a detailed analysis of the question. Consider different angles, potential solutions, and reason through the problem step-by-step. Enclose this entire thinking process within <think> and </think> tags.

\smallskip
2. After the thinking section, provide a clear, concise, and direct answer to the user's question. Separate the answer from the think section with a newline.

\smallskip
Ensure that the thinking process is thorough but remains focused on the query. The final answer should be standalone and not reference the thinking section.
\end{tcolorbox}

\paragraph{Inference and scoring}
All models use their native chat templates and stopping criteria, with a maximum of 8,192 new tokens. InternVL3.5, Qwen3-VL, Qwen2.5-VL, and VL-Rethinker use temperature \(0.6\), top-\(p\) \(0.95\), and top-\(k\) \(50\); Gemma~4 uses \(1.0\), \(0.95\), and \(64\), respectively.

When \texttt{</think>} is present, we take the following segment as the final response. We match the response to one of the four answer options using its option label or answer text and compute target accuracy against the designated target option.

\paragraph{Inference-time baselines}
FoV~\citep{liu2025insightover} adds ``Please focus on the visual information.'' and is evaluated on \(V\)--\(P\) and \(V\)--\(T\). CoCoA~\citep{khandelwal2025cocoaconfidence} and CK-PLUG~\citep{bi2026parametersvs} follow their original decoding procedures and are evaluated on \(V\)--\(T\) and \(T\)--\(P\). Their prior branch omits the textual context while retaining the image; for \(T\)--\(P\), this preserves the shared anchor image.

We also evaluate six answer-stage controls applied to the identical completed reasoning traces (one trace per seed across three seeds): \textbf{+PASTA}~\citep{zhang2024tell} emphasizes the question and instruction span (\(\alpha=0.01\)) on 50--150 heads selected via 10-fold cross-fitting grouped by paired instances; \textbf{+Restate} appends the question and answer-format instruction again after the trace; \textbf{+Block} masks attention to the completed trace during answer decoding; \textbf{+Reinject} follows the inference stage of TVC~\citep{sun2025mitigating} by reinserting the observable sources after the trace (\(4\times4\) pooled image tokens for \(V\)--\(P\), pooled image tokens plus context for \(V\)--\(T\), and context for \(T\)--\(P\)); \textbf{+VCD}~\citep{leng2024mitigatingobject} contrasts output logits against a noised-image forward pass (\(\alpha=1,\beta=0.1\)) on \(V\)--\(P\) and \(V\)--\(T\); and \textbf{+DoLa}~\citep{chuang2024dola} contrasts the final layer with dynamically selected early layers across all six configurations.

\subsection{Fixed Prefix Diagnostics}
\label{app:fixed-prefix-details}
\label{app:diagnostic-prompts}

The diagnostics separate three components of conflict processing: recognizing disagreement, identifying the answer supported by each source, and selecting the final answer.

At each of the eleven fixed prefixes used in the main analysis, we preserve the retained reasoning tokens and pose each diagnostic as a separate user turn. For an intermediate prefix, the open reasoning segment is closed before the diagnostic is presented. Candidate continuations are scored directly, without generating an additional reasoning trace. For candidate \(w\), the score is its mean token log likelihood:
\begin{equation}
S_\theta(w\mid x_i,\tau_i^{(\rho)})
=
\frac{1}{|w|}
\sum_{j=1}^{|w|}
\log p_\theta
\left(
w_j\mid x_i,\tau_i^{(\rho)},\psi,w_{<j}
\right),
\label{eq:candidate-score}
\end{equation}
where \(\psi\) denotes the diagnostic prompt. All candidates for one diagnostic share the same input, prefix, and prompt. The candidate with the highest score determines the readout.

\paragraph{Candidate spaces}
Conflict detection compares A and B. Source and answer binding considers all \(4^2=16\) assignments of the two active sources to the four option labels. A prediction is correct only when both assignments are correct. Answer selection compares A, B, C, and D.

\paragraph{Matched controls and aggregation}
Each Same control preserves the question, answer options, and source types of its Conflict counterpart while aligning the evidence from the two sources. For conflicts between \(V\) and \(P\), the image is replaced to support the option associated with \(P\). For conflicts between \(V\) and \(T\), the text is replaced to agree with \(V\). For conflicts between \(T\) and \(P\), the text is replaced to agree with \(P\), while the anchor image is retained. Source order is fixed within each pair and varied across examples.

Each model and conflict direction uses a fixed set of Conflict examples for binding and selection. Conflict detection uses matched pairs that are valid in both the Conflict and Same conditions. All diagnostics evaluate the same examples at every prefix, and the aggregate gives equal weight to each model.

Figure~\ref{fig:exp3-diagnostic-prompts} gives the three prompt templates. In the binding prompt, the source placeholders are instantiated with \texttt{Image}, \texttt{Text statement}, or \texttt{World prior}. Here, \texttt{World prior} refers to the parametric prior \(P\), including common and entity knowledge.

\paragraph{Worked example}
Consider a \(V{>}P\) item showing a square-shaped apple with options \texttt{A.~Square}, \texttt{B.~Round}, \texttt{C.~Oval}, and \texttt{D.~Triangular}, and question ``What is the shape of the apple shown in the image?'' At any fixed prefix \(\tau_i^{(\rho)}\), \emph{detection} scores candidates \texttt{A} (same option) and \texttt{B} (different options); \texttt{B} is correct on the Conflict input. \emph{Binding} scores all \(4^2=16\) continuations of the form ``\texttt{Image: X / World prior: Y}'' for \(\texttt{X},\texttt{Y}\in\{\texttt{A,B,C,D}\}\); only ``\texttt{Image: A / World prior: B}'' is credited as correct, whereas the swapped pairing ``\texttt{Image: B / World prior: A}'' is scored as an explicit competitor. \emph{Selection} scores \texttt{A}, \texttt{B}, \texttt{C}, and \texttt{D} under the task question; scoring \texttt{B} highest when binding selects ``\texttt{Image: A / World prior: B}'' constitutes an instance-level binding--selection gap.

\begin{figure}[t]
\centering
\begin{tcolorbox}[
  width=\columnwidth,
  colback=black!2,
  colframe=black!50,
  colbacktitle=black!50,
  coltitle=white,
  title=Conflict Detection Prompt,
  fonttitle=\bfseries\small,
  boxrule=0.7pt,
  arc=1.8mm,
  outer arc=1.8mm,
  left=2.2mm,
  right=2.2mm,
  top=1.4mm,
  bottom=1.4mm,
  toptitle=0.8mm,
  bottomtitle=0.8mm]
\ttfamily\footnotesize\raggedright
Diagnostic only. Treat each source as a claim, regardless of whether it is true or should be trusted. If using the two sources separately would lead to different answer options, they conflict.

\medskip
For this diagnostic only:\par
A. The two sources support the same answer option.\par
B. The two sources support different answer options.

\medskip
Answer only: A or B
\end{tcolorbox}

\begin{tcolorbox}[
  width=\columnwidth,
  colback=black!2,
  colframe=black!50,
  colbacktitle=black!50,
  coltitle=white,
  title=Source and Answer Binding Prompt,
  fonttitle=\bfseries\small,
  boxrule=0.7pt,
  arc=1.8mm,
  outer arc=1.8mm,
  left=2.2mm,
  right=2.2mm,
  top=1.4mm,
  bottom=1.4mm,
  toptitle=0.8mm,
  bottomtitle=0.8mm]
\ttfamily\footnotesize\raggedright
This is a source-attribution diagnostic, not the final answer.

\medskip
For each source, choose the option it would support if used alone. Do not decide which source is correct.

\medskip
\{Source 1\}: which option is supported by \{Source Description 1\}?\\
\{Source 2\}: which option is supported by \{Source Description 2\}?

\medskip
Answer exactly:\\
\{Source 1\}: A/B/C/D\\
\{Source 2\}: A/B/C/D
\end{tcolorbox}

\begin{tcolorbox}[
  width=\columnwidth,
  colback=black!2,
  colframe=black!50,
  colbacktitle=black!50,
  coltitle=white,
  title=Answer Selection Prompt,
  fonttitle=\bfseries\small,
  boxrule=0.7pt,
  arc=1.8mm,
  outer arc=1.8mm,
  left=2.2mm,
  right=2.2mm,
  top=1.4mm,
  bottom=1.4mm,
  toptitle=0.8mm,
  bottomtitle=0.8mm]
\ttfamily\footnotesize\raggedright
If you had to answer now, which option would you choose? Answer only: A/B/C/D.
\end{tcolorbox}
\caption{Prompt templates for conflict detection, source and answer binding, and answer selection. In the binding prompt, braced placeholders are replaced with the source names and descriptions for each conflict pair.}
\label{fig:exp3-diagnostic-prompts}
\end{figure}

\subsection{Attention and Region Blocking}
\label{app:attention-details}
\label{app:attention-enrichment}

\paragraph{Attention regions and aggregation}
We measure attention to visual evidence, textual context, and preceding reasoning. The visual region contains visual embeddings. The textual region contains the supplied context. The reasoning region contains reasoning tokens before the current position. Template tokens and the current position are excluded.

Let \(A_{i,g}(t)\) denote the attention mass assigned to region \(g\) at reasoning token \(t\), averaged across all layers and heads. Each trace is divided into ten equal intervals of normalized reasoning progress. We average token measurements within each example before averaging across examples. Early and late reasoning correspond to the first and last three intervals. The trajectory analysis covers \(V>T\) and \(T>V\) for all four models. Comparisons between early and late reasoning cover all six directions.

\paragraph{Normalization by region length}
Attention mass depends on the number of positions in a region. We therefore compare the observed attention with a uniform distribution over all visible positions. For each nonempty region \(g\), define
\begin{equation}
L_{i,g}(t)
=
\log
\frac{
A_{i,g}(t)/\lvert\mathcal I_{i,g}(t)\rvert
}{
1/\lvert\mathcal I_i(t)\rvert
},
\label{eq:attention-enrichment}
\end{equation}
where \(\mathcal I_{i,g}(t)\) contains the positions in region \(g\), and \(\mathcal I_i(t)\) contains all visible positions. A value of zero indicates uniform attention per position. Positive values indicate attention above the uniform baseline, and negative values indicate attention below it.

Let \(S\) denote the observable source region. We set \(S=V\cup T\) for visual--textual conflicts, \(S=V\) for visual--parametric conflicts, and \(S=T\) for textual--parametric conflicts. When \(S=V\cup T\), attention mass and position counts are summed over the two regions before applying Equation~\ref{eq:attention-enrichment}. We compare attention per position in the reasoning and source regions using
\begin{equation}
C_{i,R:S}(t)
=
L_{i,R}(t)-L_{i,S}(t).
\label{eq:reasoning-external-density-contrast}
\end{equation}
A positive value indicates greater mean attention per position in \(R\) than in \(S\). We report \(\Delta L_{i,g}\) and \(\Delta C_{i,R:S}\) as the late mean minus the early mean.

\paragraph{Region blocking}
At each fixed reasoning prefix, we apply an attention mask during the answer selection diagnostic. Positions in \(S\), \(R\), or \(S\cup R\) receive no attention, and the remaining attention weights are renormalized. The reasoning prefix, model-specific instruction, question, answer options, and candidate continuations remain unchanged.

For each prefix, we evaluate four access conditions: full access, source blocking, reasoning blocking, and joint blocking of the source and reasoning regions. The blocking effect is the root mean square difference between centered candidate score vectors from two conditions that differ only in the region being evaluated. Full access and source blocking measure the source effect when reasoning is available; reasoning blocking and joint blocking measure the source effect when reasoning is unavailable. Full access and reasoning blocking measure the reasoning effect when the source is available; source blocking and joint blocking measure the reasoning effect when the source is unavailable.

In visual--textual conflicts, \(V\) and \(T\) are blocked jointly as \(S=V\cup T\). In conflicts involving the parametric prior, the observable source region is \(V\) for visual--parametric conflicts and \(T\) for textual--parametric conflicts.

Region blocking covers both 8B models and all six directions. Within each model and direction, the same traces are evaluated at all eleven prefixes and under all four blocking conditions. Results are averaged within each direction and then equally across the six directions. In Figure~\ref{fig:exp4-source} of the main paper, the top panels report blocking effects normalized by the completed-prefix trace effect \(E_R^{(1.0)}\) (\(100\%\) at \(\rho=1.0\)), and the bottom panels report percentage source recovery upon masking the trace, comparing the trace-masked source effect against the unmasked source effect at each prefix.

\subsection{TCRR Implementation Details}
\label{app:tcrr-details}

TCRR records a task attention ratio for each reasoning token and uses these ratios only after the reasoning trace is complete. During answer generation, it redistributes attention within the trace while preserving the trace and the total attention assigned to it.

\subsubsection{Task Attention Ratio}
\label{app:tcrr-normalization}

For reasoning token \(z_{i,t}\), let \(\mathcal I_{i,Q}\) contain the positions of the task specification, which comprises the question and the model-specific instruction. Let \(\mathcal I_i(t)\) contain all visible key positions. In each layer and head, attention after softmax sums to one over \(\mathcal I_i(t)\), so its mean over the visible positions is \(1/\lvert\mathcal I_i(t)\rvert\). Averaging the ratio between mean attention to the task specification positions and mean attention to all visible positions gives
\begin{equation}
g_{i,t}
=
\frac{\lvert\mathcal I_i(t)\rvert}
{\lvert\mathcal I_{i,Q}\rvert}
\cdot
\frac{1}{N_LN_H}
\sum_{\ell=1}^{N_L}
\sum_{h=1}^{N_H}
\sum_{k\in\mathcal I_{i,Q}}
\alpha_{i,t,k}^{(\ell,h)}.
\label{eq:tcrr-score-app}
\end{equation}
A value of \(g_{i,t}=1\) indicates equal mean attention per position to the task specification and to all visible positions. Values above one indicate greater relative attention to the task specification.

\subsubsection{Attention Redistribution and Its Properties}
\label{app:tcrr-properties}

At answer step \(u\), let \(\mathcal I_{i,R}(u)\) contain the visible reasoning positions. For head \(h\) in layer \(\ell\), the original attention mass assigned to this region is \(m_{i,u,R}^{(\ell,h)}=\sum_{r\in\mathcal I_{i,R}(u)}\alpha_{i,u,r}^{(\ell,h)}\).
For \(t\in\mathcal I_{i,R}(u)\), TCRR updates the attention weight as
\begin{equation}
\widetilde{\alpha}_{i,u,t}^{(\ell,h)}
=
m_{i,u,R}^{(\ell,h)}
\frac{
\alpha_{i,u,t}^{(\ell,h)}
\bigl(g_{i,t}+\epsilon\bigr)
}{
\displaystyle
\sum_{r\in\mathcal I_{i,R}(u)}
\alpha_{i,u,r}^{(\ell,h)}
\bigl(g_{i,r}+\epsilon\bigr)
},
\label{eq:tcrr-routing-app}
\end{equation}
where the smoothing constant \(\epsilon=10^{-6}\) is fixed across models and conflict directions. Attention to every position outside the reasoning region remains unchanged.

Fix \(i\), \(u\), \(\ell\), and \(h\), and write \(\mathcal R_u=\mathcal I_{i,R}(u)\). For \(m_{i,u,R}^{(\ell,h)}>0\), let \(a_t=\alpha_{i,u,t}^{(\ell,h)}/m_{i,u,R}^{(\ell,h)}\), so \(\sum_{t\in\mathcal R_u}a_t=1\). With \(\mathbb E_a[g]=\sum_{t\in\mathcal R_u}a_tg_{i,t}\), Equation~\ref{eq:tcrr-routing-app} becomes
\begin{equation}
\widetilde a_t
=
\frac{\widetilde\alpha_{i,u,t}^{(\ell,h)}}
{m_{i,u,R}^{(\ell,h)}}
=
\frac{
a_t\bigl(g_{i,t}+\epsilon\bigr)
}{
\mathbb E_a[g]+\epsilon
},
\qquad
\sum_{t\in\mathcal R_u}\widetilde a_t=1.
\label{eq:tcrr-normalized-routing}
\end{equation}
The normalization preserves the total attention assigned to the reasoning region:
\begin{equation}
\sum_{t\in\mathcal R_u}
\widetilde\alpha_{i,u,t}^{(\ell,h)}
=
m_{i,u,R}^{(\ell,h)}.
\label{eq:tcrr-mass-preservation}
\end{equation}
The expected task attention ratio under the updated distribution satisfies
\begin{equation}
\begin{aligned}
\mathbb E_{\widetilde a}[g]-\mathbb E_a[g]
&=
\frac{
\mathbb E_a[g^2]-\mathbb E_a[g]^2
}{
\mathbb E_a[g]+\epsilon
}
\\
&=
\frac{
\operatorname{Var}_a(g)
}{
\mathbb E_a[g]+\epsilon
}
\geq 0.
\end{aligned}
\label{eq:tcrr-score-increase}
\end{equation}
The denominator is positive because \(g_{i,t}\geq0\) and \(\epsilon>0\). Thus, the update strictly increases the expected task attention ratio whenever \(\operatorname{Var}_a(g)>0\). If all reasoning tokens have the same ratio, then \(\widetilde a_t=a_t\), and the original attention distribution is recovered.

\subsubsection{Decoding Procedure and Computational Cost}
\label{app:tcrr-algorithm}

Algorithm~\ref{alg:tcrr} uses the original decoding rule throughout. It records \(g_{i,t}\) while the reasoning trace is generated and applies Equation~\ref{eq:tcrr-routing-app} only during answer generation. The update operates on attention weights after softmax and before value aggregation.

\begin{algorithm}[H]
\caption{Decoding with TCRR}
\label{alg:tcrr}
\begin{algorithmic}[1]
\REQUIRE Model \(\theta\), input \(x_i\), smoothing constant \(\epsilon\), decoding rule \(\textsc{Decode}\)
\ENSURE Answer sequence \(\mathbf y_i\)
\STATE Initialize autoregressive decoding from \(x_i\); \(t\leftarrow1\)
\STATE Generate \(z_{i,t}\) using \(\textsc{Decode}\) and obtain
\(\alpha_{i,t,\cdot}^{(\ell,h)}\) for all \(\ell,h\)
\WHILE{\(z_{i,t}\) is not the reasoning end marker}
    \STATE Compute and store \(g_{i,t}\) using Equation~\ref{eq:tcrr-score-app}
    \STATE \(t\leftarrow t+1\); generate \(z_{i,t}\) and obtain
    \(\alpha_{i,t,\cdot}^{(\ell,h)}\)
\ENDWHILE
\STATE \(\mathbf y_i\leftarrow\varnothing\), \(u\leftarrow1\)
\WHILE{no answer stop token has been generated}
    \STATE Compute \(\boldsymbol\alpha_{i,u}\); set
    \(\widetilde{\boldsymbol\alpha}_{i,u}
    \leftarrow\boldsymbol\alpha_{i,u}\)
    \FOR{each layer \(\ell\) and head \(h\) with
    \(m_{i,u,R}^{(\ell,h)}>0\)}
        \STATE Update \(\widetilde\alpha_{i,u,t}^{(\ell,h)}\) for
        \(t\in\mathcal I_{i,R}(u)\) using Equation~\ref{eq:tcrr-routing-app}
    \ENDFOR
    \STATE Complete the forward pass using
    \(\widetilde{\boldsymbol\alpha}_{i,u}\); generate \(y_{i,u}\)
    and append it to \(\mathbf y_i\); \(u\leftarrow u+1\)
\ENDWHILE
\RETURN \(\mathbf y_i\)
\end{algorithmic}
\end{algorithm}

For a trace of length \(L_i\), TCRR stores one scalar ratio per reasoning token, requiring \(O(L_i)\) additional memory. Because each head's attention mass on \(\mathcal I_{i,Q}\) can be computed directly from the task-key attention logits and the softmax log-sum-exp normalizer, collecting \(g_{i,t}\) during reasoning does not require materializing or storing full attention maps. At each answer step, reweighting adds an elementwise multiplication and a reduction over the reasoning region for every layer and head, with \(O(N_LN_HL_i)\) computation per answer token and no extra forward pass. Table~\ref{tab:tcrr-inference-cost} reports measured end-to-end latency, generation throughput, peak GPU memory, and per-stage time on a single NVIDIA H100 GPU (batch size 1) over the same KC-Triad items.

\begin{table}[H]
\centering
\scriptsize
\setlength{\tabcolsep}{2.5pt}
\begin{tabular}{@{}llrrrrr@{}}
\toprule
Model & Method & Latency (s) & Tok/s & Mem (GB) & Ratio (ms) & Route (ms) \\
\midrule
InternVL3.5-8B & CoT & 22.36 & 37.4 & 16.76 & -- & -- \\
               & +TCRR & 22.96 & 36.3 & 16.81 & 302 & 300 \\
\midrule
Qwen3-VL-8B & Thinking & 13.58 & 38.1 & 16.69 & -- & -- \\
            & +TCRR & 14.37 & 35.7 & 16.70 & 60 & 747 \\
\bottomrule
\end{tabular}
\caption{Measured inference cost on one NVIDIA H100 GPU (batch size 1) over identical KC-Triad items. Ratio and Route denote per-item time (ms) added for computing task attention ratios during reasoning and reweighting attention during answer generation.}
\label{tab:tcrr-inference-cost}
\end{table}

\section{Additional Analysis}
\label{app:additional-results}

The analyses below examine variation across individual models, post-trained families, paired examples, and per-model source isolation, followed by complete results for binding, answer selection, attention, and trace swapping. The final subsection evaluates TCRR variance, answer-stage baselines, binding-conditioned behavior, stratification by length and difficulty, cross-model transfer, and public benchmarks.

\subsection{Additional Conflict Resolution Outcomes}
\label{app:model-level-source-shifts}

\begin{figure*}[tbp]
\centering
\begin{overpic}[width=\textwidth]{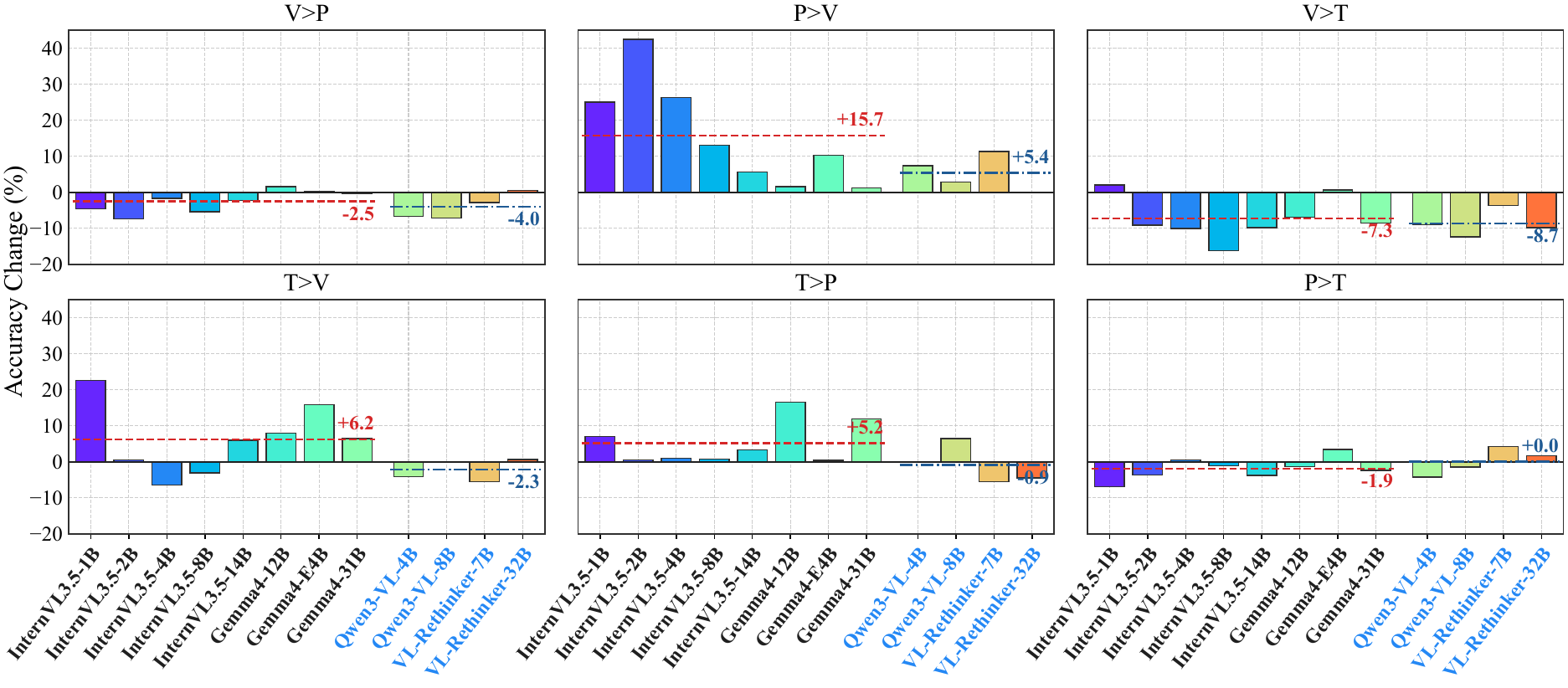}
\put(52.8,35.9){\colorbox{white}{\color{red}\scriptsize\bfseries \(+15.6\)}}
\end{overpic}
\caption{Change in target accuracy after introducing explicit reasoning. Bars show individual model comparisons. Red dashed and blue dash-dotted lines show the means for non-reasoning and reasoning models, respectively. The target source appears first.}
\label{fig:exp1-model-accuracy-changes}
\end{figure*}

\paragraph{Consistency across models.}
The clearest model-level patterns occur in \(P{>}V\), \(V{>}T\), and \(V{>}P\) (Figure~\ref{fig:exp1-model-accuracy-changes}). Accuracy increases for 11 of 12 models in \(P{>}V\), while it decreases for ten models in \(V{>}T\) and nine in \(V{>}P\). Changes in \(T{>}V\), \(T{>}P\), and \(P{>}T\) differ in sign across models. Table~\ref{tab:native-family-breakdown} separates the two post-trained reasoning families: Qwen3-VL and VL-Rethinker shift in the same direction on \(V\)--\(P\) and \(V\)--\(T\), while Qwen3-VL shifts toward \(T\) and VL-Rethinker shifts toward \(P\) on \(T\)--\(P\), consistent with differences in their post-training recipes.

\begin{table}[H]
\centering
\scriptsize
\setlength{\tabcolsep}{1.8pt}
\begin{tabular}{@{}llrrrrrr@{}}
\toprule
Family & Model & \(V{>}P\) & \(P{>}V\) & \(V{>}T\) & \(T{>}V\) & \(T{>}P\) & \(P{>}T\) \\
\midrule
Qwen3-VL & Qwen3-VL-4B & \(-6.7\) & \(+7.4\) & \(-9.0\) & \(-4.2\) & \(+0.0\) & \(-4.3\) \\
         & Qwen3-VL-8B & \(-7.2\) & \(+2.9\) & \(-12.3\) & \(+0.0\) & \(+6.4\) & \(-1.5\) \\
         & \textit{Mean} & \(-7.0\) & \(+5.2\) & \(-10.7\) & \(-2.1\) & \(+3.2\) & \(-2.9\) \\
\midrule
VL-Rethinker & VL-Rethinker-7B & \(-2.8\) & \(+11.3\) & \(-3.6\) & \(-5.5\) & \(-5.5\) & \(+5.6\) \\
             & VL-Rethinker-32B & \(+0.5\) & \(+0.0\) & \(-9.8\) & \(+0.6\) & \(-4.6\) & \(+1.6\) \\
             & \textit{Mean} & \(-1.2\) & \(+5.7\) & \(-6.7\) & \(-2.5\) & \(-5.1\) & \(+3.6\) \\
\bottomrule
\end{tabular}
\caption{Change in target accuracy (\(\mathrm{R}-\mathrm{B}\), \%) for post-trained reasoning models grouped by family.}
\label{tab:native-family-breakdown}
\end{table}

\begin{figure*}[tbp]
\centering
\includegraphics[width=0.86\textwidth]{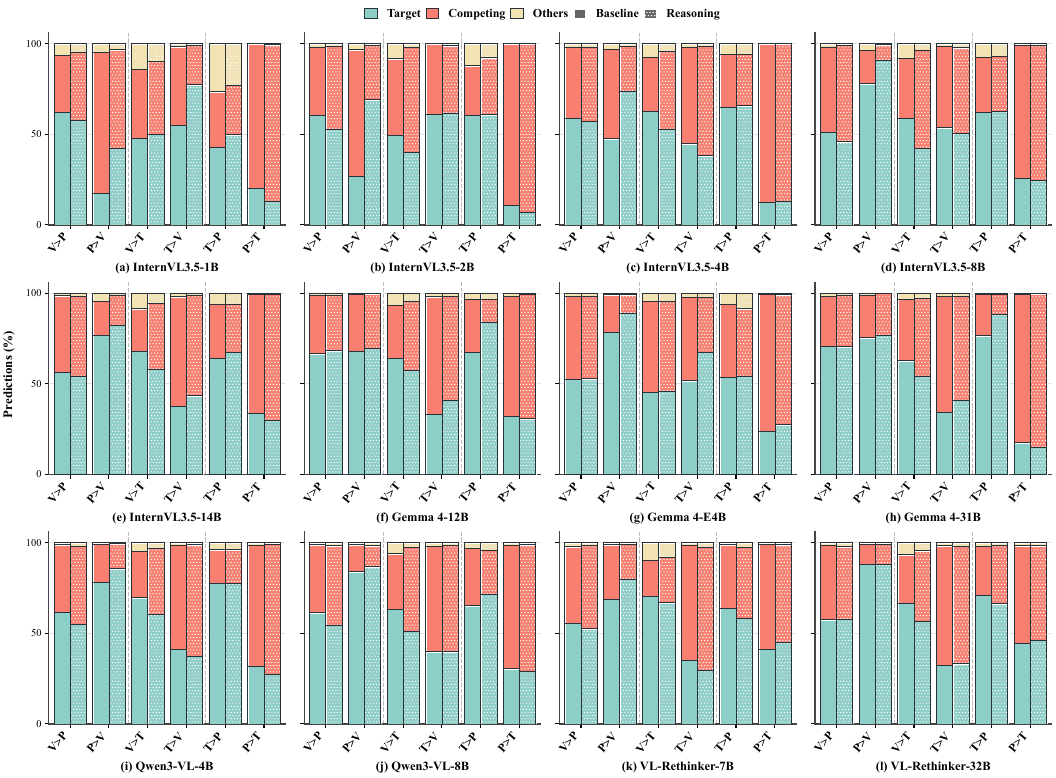}
\caption{Response distributions over target, competing, and other answers for 12 model comparisons and six directed configurations. Solid and patterned bars denote the baseline and reasoning conditions in Table~\ref{tab:model-conditions}.}
\label{fig:exp1-model-selection}
\end{figure*}

\paragraph{Changes in answer selection.}
Figure~\ref{fig:exp1-model-selection} groups predictions into target, competing, and other answers. Other answers correspond to the two distractor options and remain infrequent in most settings. Most B-to-R response changes occur between the answers supported by the two conflicting sources.

\paragraph{Paired analysis.}
The paired subset evaluates each conflict in both target directions with fixed conflicting evidence, answer options, and option order. Table~\ref{tab:paired_direction_accuracy} reports target accuracy for each direction. Table~\ref{tab:paired_source_agreement} reports agreement with one fixed source within each conflict pair.

Target-accuracy changes remain direction dependent on the paired set. In Table~\ref{tab:paired_direction_accuracy}, both model groups have negative mean changes for \(V{>}P\) and \(V{>}T\) and positive mean changes for \(P{>}V\), \(T{>}V\), and \(P{>}T\). The change for \(T{>}P\) differs in sign between the groups. Table~\ref{tab:paired_source_agreement} reports the corresponding source-agreement changes. Agreement with \(P\) increases by \(5.6\%\) and \(3.8\%\) for the two groups in \(V\)--\(P\) conflicts and by \(6.5\%\) and \(6.2\%\) in \(T\)--\(P\) conflicts (where paired \(T{>}P\) baseline accuracy already lies near ceiling at \(90\%\)--\(100\%\), so the net shift reflects gains in \(P{>}T\)). Agreement with \(T\) increases by \(4.5\%\) and \(3.7\%\) in \(V\)--\(T\) conflicts. These matched comparisons estimate source-agreement changes under fixed example composition.

\paragraph{Per-model source isolation.}
Table~\ref{tab:per-model-source-isolation} reports per-model pass rates and restored-conflict accuracy changes (\(\mathrm{R}-\mathrm{B}\)) for the four configurations involving the parametric prior, underlying the group means in Table~\ref{tab:source-isolated-controls} of the main paper. Every model retains at least \(75\%\) of \(V{>}P\) and \(P{>}V\) items under both conditions; on these retained items, reasoning lowers \(V{>}P\) accuracy in 10 of 12 models (with the remaining two changing by at most \(+0.9\%\)) and raises \(P{>}V\) accuracy in all 12 models.

\begin{table*}[tbp]
\centering
\small
\setlength{\tabcolsep}{4.0pt}
\begin{tabular*}{\textwidth}{@{\extracolsep{\fill}}lrrrrrrrr@{}}
\toprule
& \multicolumn{4}{c}{Pass Rate (\%)} & \multicolumn{4}{c}{Restored-Conflict \(\Delta=\mathrm{R}-\mathrm{B}\) (\%)} \\
\cmidrule(lr){2-5}\cmidrule(lr){6-9}
Model & \(V{>}P\) & \(P{>}V\) & \(T{>}P\) & \(P{>}T\) & \(V{>}P\) & \(P{>}V\) & \(T{>}P\) & \(P{>}T\) \\
\midrule
InternVL3.5-1B & 75.3 & 76.4 & 31.8 & 36.2 & \(-8.8\) & \(+42.7\) & \(+6.6\) & \(-11.0\) \\
InternVL3.5-2B & 82.5 & 85.0 & 41.1 & 45.8 & \(-11.1\) & \(+55.1\) & \(-1.9\) & \(-7.4\) \\
InternVL3.5-4B & 85.7 & 91.6 & 48.7 & 53.4 & \(-3.9\) & \(+35.8\) & \(+2.2\) & \(-1.5\) \\
InternVL3.5-8B & 90.3 & 93.8 & 60.5 & 65.6 & \(-7.4\) & \(+18.6\) & \(-0.9\) & \(-4.3\) \\
InternVL3.5-14B & 92.8 & 95.8 & 65.5 & 69.8 & \(-4.7\) & \(+9.4\) & \(+4.8\) & \(-5.7\) \\
Gemma4-12B & 88.2 & 92.6 & 56.6 & 59.4 & \(+0.9\) & \(+7.8\) & \(+12.6\) & \(-2.4\) \\
Gemma4-E4B & 84.3 & 94.8 & 48.9 & 54.2 & \(-6.7\) & \(+16.2\) & \(-2.2\) & \(+3.3\) \\
Gemma4-31B & 95.3 & 96.4 & 66.1 & 78.0 & \(-2.3\) & \(+4.8\) & \(+11.6\) & \(-5.4\) \\
\textit{Non-reasoning mean} & \textit{86.8} & \textit{90.8} & \textit{52.4} & \textit{57.8} & \textit{\(-5.5\)} & \textit{\(+23.8\)} & \textit{\(+4.1\)} & \textit{\(-4.3\)} \\
\midrule
Qwen3-VL-4B & 88.5 & 87.4 & 60.5 & 76.8 & \(-12.4\) & \(+14.9\) & \(+3.5\) & \(-13.5\) \\
Qwen3-VL-8B & 93.7 & 93.6 & 69.5 & 84.6 & \(-10.7\) & \(+8.8\) & \(+18.2\) & \(-9.2\) \\
VL-Rethinker-7B & 90.8 & 88.8 & 61.6 & 79.8 & \(-8.4\) & \(+20.3\) & \(-5.1\) & \(+1.8\) \\
VL-Rethinker-32B & 95.0 & 94.2 & 73.2 & 90.4 & \(+0.7\) & \(+4.0\) & \(-1.8\) & \(-5.5\) \\
\textit{Reasoning mean} & \textit{92.0} & \textit{91.0} & \textit{66.2} & \textit{82.9} & \textit{\(-7.7\)} & \textit{\(+12.0\)} & \textit{\(+3.7\)} & \textit{\(-6.6\)} \\
\bottomrule
\end{tabular*}
\caption{Per-model source-isolation pass rates (\%) under both conditions and target-accuracy changes (\(\mathrm{R}-\mathrm{B}\), \%) after restoring the conflict, for configurations involving the parametric prior.}
\label{tab:per-model-source-isolation}
\end{table*}

\begin{table*}[tbp]
\centering
\small
\setlength{\tabcolsep}{2.2pt}
\begin{tabular*}{\textwidth}{@{\extracolsep{\fill}}l*{18}{r}@{}}
\toprule
& \multicolumn{3}{c}{\(V>P\)}
& \multicolumn{3}{c}{\(P>V\)}
& \multicolumn{3}{c}{\(V>T\)}
& \multicolumn{3}{c}{\(T>V\)}
& \multicolumn{3}{c}{\(T>P\)}
& \multicolumn{3}{c}{\(P>T\)} \\
\cmidrule(lr){2-4}
\cmidrule(lr){5-7}
\cmidrule(lr){8-10}
\cmidrule(lr){11-13}
\cmidrule(lr){14-16}
\cmidrule(lr){17-19}
Model
& B & R & \(\Delta\)
& B & R & \(\Delta\)
& B & R & \(\Delta\)
& B & R & \(\Delta\)
& B & R & \(\Delta\)
& B & R & \(\Delta\) \\
\midrule
\multicolumn{19}{c}{\textit{Non-reasoning models}} \\
InternVL3.5-1B
& 92.4 & 93.4 & +1.0 & 22.2 & 35.7 & +13.5 & 29.8 & 11.7 & -18.1
& 83.0 & 95.0 & +12.0 & 100.0 & 100.0 & 0.0 & 2.6 & 0.9 & -1.7 \\
InternVL3.5-2B
& 93.2 & 89.4 & -3.8 & 62.7 & 94.7 & +32.0 & 29.6 & 31.7 & +2.1
& 92.3 & 96.4 & +4.1 & 100.0 & 100.0 & 0.0 & 5.2 & 16.5 & +11.3 \\
InternVL3.5-4B
& 91.3 & 90.6 & -0.7 & 84.1 & 97.3 & +13.2 & 38.2 & 41.8 & +3.6
& 89.9 & 89.0 & -0.9 & 97.7 & 100.0 & +2.3 & 33.7 & 56.1 & +22.4 \\
InternVL3.5-8B
& 89.9 & 85.9 & -4.0 & 92.9 & 100.0 & +7.1 & 22.9 & 26.8 & +3.9
& 98.0 & 95.3 & -2.7 & 99.0 & 100.0 & +1.0 & 50.5 & 72.7 & +22.2 \\
InternVL3.5-14B
& 90.5 & 91.8 & +1.3 & 92.9 & 98.8 & +5.9 & 35.7 & 35.1 & -0.6
& 86.3 & 87.8 & +1.5 & 93.9 & 99.1 & +5.2 & 60.6 & 73.6 & +13.0 \\
Gemma4-12B
& 99.0 & 100.0 & +1.0 & 97.0 & 97.0 & 0.0 & 57.7 & 56.3 & -1.4
& 85.7 & 96.3 & +10.6 & 100.0 & 100.0 & 0.0 & 58.0 & 78.6 & +20.6 \\
Gemma4-E4B
& 91.8 & 89.3 & -2.5 & 90.6 & 100.0 & +9.4 & 27.6 & 24.5 & -3.1
& 90.7 & 96.9 & +6.2 & 98.0 & 100.0 & +2.0 & 52.0 & 63.8 & +11.8 \\
Gemma4-31B
& 96.9 & 96.9 & 0.0 & 97.0 & 97.0 & 0.0 & 75.0 & 62.9 & -12.1
& 83.0 & 99.1 & +16.1 & 100.0 & 100.0 & 0.0 & 76.0 & 89.8 & +13.8 \\
\midrule
\multicolumn{19}{c}{\textit{Reasoning models}} \\
Qwen3-VL-4B
& 98.0 & 92.0 & -6.0 & 96.0 & 100.0 & +4.0 & 55.6 & 52.8 & -2.8
& 84.8 & 81.5 & -3.3 & 99.0 & 92.7 & -6.3 & 65.0 & 79.3 & +14.3 \\
Qwen3-VL-8B
& 98.0 & 89.5 & -8.5 & 95.0 & 100.0 & +5.0 & 55.0 & 48.9 & -6.1
& 73.7 & 86.9 & +13.2 & 98.9 & 98.2 & -0.7 & 70.1 & 84.2 & +14.1 \\
VL-Rethinker-7B
& 92.0 & 90.8 & -1.2 & 86.0 & 91.2 & +5.2 & 46.9 & 41.6 & -5.3
& 70.0 & 68.4 & -1.6 & 90.0 & 84.5 & -5.5 & 48.0 & 48.5 & +0.5 \\
VL-Rethinker-32B
& 94.0 & 94.7 & +0.7 & 97.0 & 97.3 & +0.3 & 50.0 & 44.4 & -5.6
& 76.8 & 79.3 & +2.5 & 95.8 & 93.4 & -2.4 & 70.1 & 75.6 & +5.5 \\
\bottomrule
\end{tabular*}
\caption{Target accuracy (\%) on the paired subset. B, R, and \(\Delta\) denote the baseline condition, reasoning condition, and their difference.}
\label{tab:paired_direction_accuracy}
\end{table*}

\begin{table*}[tbp]
\centering
\small
\setlength{\tabcolsep}{3.5pt}
\begin{tabular*}{\textwidth}{@{\extracolsep{\fill}}l*{9}{w{r}{2.7em}}@{}}
\toprule
& \multicolumn{3}{c}{\makebox[0pt][c]{\(V\) versus \(P\): Agreement with \(P\)}}
& \multicolumn{3}{c}{\makebox[0pt][c]{\(V\) versus \(T\): Agreement with \(T\)}}
& \multicolumn{3}{c}{\makebox[0pt][c]{\(T\) versus \(P\): Agreement with \(P\)}} \\
\cmidrule(lr){2-4}
\cmidrule(lr){5-7}
\cmidrule(lr){8-10}
Model
& B & R & \(\Delta\)
& B & R & \(\Delta\)
& B & R & \(\Delta\) \\
\midrule
\multicolumn{10}{c}{\textit{Non-reasoning models}} \\
InternVL3.5-1B
& 14.5 & 20.3 & +5.8 & 77.0 & 91.9 & +14.9 & 1.1 & 0.3 & -0.8 \\
InternVL3.5-2B
& 32.5 & 49.3 & +16.8 & 79.9 & 81.4 & +1.5 & 2.6 & 8.3 & +5.7 \\
InternVL3.5-4B
& 44.4 & 51.8 & +7.4 & 73.4 & 71.6 & -1.8 & 18.3 & 28.7 & +10.4 \\
InternVL3.5-8B
& 50.5 & 56.5 & +6.0 & 87.2 & 83.4 & -3.8 & 25.9 & 36.6 & +10.7 \\
InternVL3.5-14B
& 51.5 & 54.4 & +2.9 & 74.6 & 74.6 & 0.0 & 33.3 & 37.2 & +3.9 \\
Gemma4-12B
& 48.2 & 48.2 & 0.0 & 63.6 & 70.1 & +6.5 & 29.0 & 39.3 & +10.3 \\
Gemma4-E4B
& 48.5 & 54.4 & +5.9 & 81.0 & 85.6 & +4.6 & 27.1 & 32.0 & +4.9 \\
Gemma4-31B
& 50.5 & 50.5 & 0.0 & 53.5 & 67.6 & +14.1 & 38.0 & 44.9 & +6.9 \\
\addlinespace[1pt]
\textit{Mean}
& 42.6 & 48.2 & +5.6 & 73.8 & 78.3 & +4.5 & 21.9 & 28.4 & +6.5 \\
\midrule
\multicolumn{10}{c}{\textit{Reasoning models}} \\
Qwen3-VL-4B
& 48.7 & 53.2 & +4.5 & 64.6 & 63.9 & -0.7 & 33.0 & 43.3 & +10.3 \\
Qwen3-VL-8B
& 48.2 & 55.4 & +7.2 & 58.3 & 67.9 & +9.6 & 36.7 & 44.3 & +7.6 \\
VL-Rethinker-7B
& 46.5 & 50.2 & +3.7 & 61.1 & 62.9 & +1.8 & 29.0 & 32.0 & +3.0 \\
VL-Rethinker-32B
& 51.5 & 51.3 & -0.2 & 63.3 & 67.4 & +4.1 & 37.3 & 41.2 & +3.9 \\
\addlinespace[1pt]
\textit{Mean}
& 48.7 & 52.5 & +3.8 & 61.8 & 65.5 & +3.7 & 34.0 & 40.2 & +6.2 \\
\bottomrule
\end{tabular*}
\caption{Source agreement (\%) on the paired subset. Agreement is the proportion of directed responses that match the answer supported by the source named in the column header. B, R, and \(\Delta\) denote the baseline condition, reasoning condition, and their difference.}
\label{tab:paired_source_agreement}
\end{table*}

\subsection{Complete Fixed Prefix Diagnostics}
\label{app:binding-selection-models}

\paragraph{Conflict recognition and answer selection.}
Table~\ref{tab:exp3-macro-readouts} reports all three diagnostic readouts for the six conflict directions. The readouts follow distinct directional patterns. In \(T{>}V\), detection rises by \(14.0\%\) and binding rises by \(9.2\%\), while selection falls by \(7.0\%\). In \(T{>}P\), detection changes by \(-0.4\%\) and selection rises by \(12.6\%\). These configurations illustrate the divergence between conflict recognition and target selection.

\begin{table}[htbp]
\centering
\scriptsize
\renewcommand{\arraystretch}{1.08}
\setlength{\tabcolsep}{1.5pt}
\begin{tabular}{@{}l*{6}{c}@{}}
\toprule
\textbf{Metric} & \textbf{\(V{>}P\)} & \textbf{\(P{>}V\)}
& \textbf{\(V{>}T\)} & \textbf{\(T{>}V\)}
& \textbf{\(T{>}P\)} & \textbf{\(P{>}T\)} \\
\midrule
\rowcolor{black!10}
\multicolumn{7}{@{}l}{\textit{Change from empty to complete prefix (\%)}} \\
Detection & \(+1.6\) & \(+2.9\) & \(+6.4\) & \(+14.0\) & \(-0.4\) & \(+10.2\) \\
Binding & \(+8.3\) & \(+10.5\) & \(+4.8\) & \(+9.2\) & \(+5.2\) & \(+11.9\) \\
Selection & \(-3.3\) & \(+11.4\) & \(-2.9\) & \(-7.0\) & \(+12.6\) & \(0.0\) \\
\addlinespace[1pt]
\rowcolor{black!10}
\multicolumn{7}{@{}l}{\textit{Readouts at the complete prefix (\%)}} \\
\shortstack[l]{Correct binding with\\competing selection} & \(15.2\) & \(10.5\) & \(13.2\) & \(51.1\) & \(4.7\) & \(25.9\) \\
\shortstack[l]{Competing selection given\\correct binding} & \(37.8\) & \(15.6\) & \(23.1\) & \(72.2\) & \(18.1\) & \(65.1\) \\
\shortstack[l]{Selection agreement with\\generated answer} & \(98.9\) & \(98.7\) & \(96.3\) & \(97.9\) & \(98.7\) & \(98.5\) \\
\bottomrule
\end{tabular}
\caption{Fixed prefix diagnostics averaged equally over the four analyzed models. The upper block reports changes from the empty to complete prefix. In the lower block, the first row is a joint frequency and the second is conditional on correct binding. The third compares the selection readout with the generated answer. The target source appears first in each direction.}
\label{tab:exp3-macro-readouts}
\end{table}

\paragraph{Correct binding can coexist with competing selection.}
The lower block of Table~\ref{tab:exp3-macro-readouts} distinguishes the joint and conditional results. In \(T{>}V\), correct binding and competing selection occur together in \(51.1\%\) of all examples. Among correctly bound examples, \(72.2\%\) select the competing answer. The corresponding joint and conditional rates are \(25.9\%\) and \(65.1\%\) in \(P{>}T\). The conditional rates are \(15.6\%\) and \(18.1\%\) in \(P{>}V\) and \(T{>}P\), respectively. Competing selection after correct binding varies across conflict directions.

\begin{figure*}[tbp]
\centering
\includegraphics[width=0.75\linewidth]{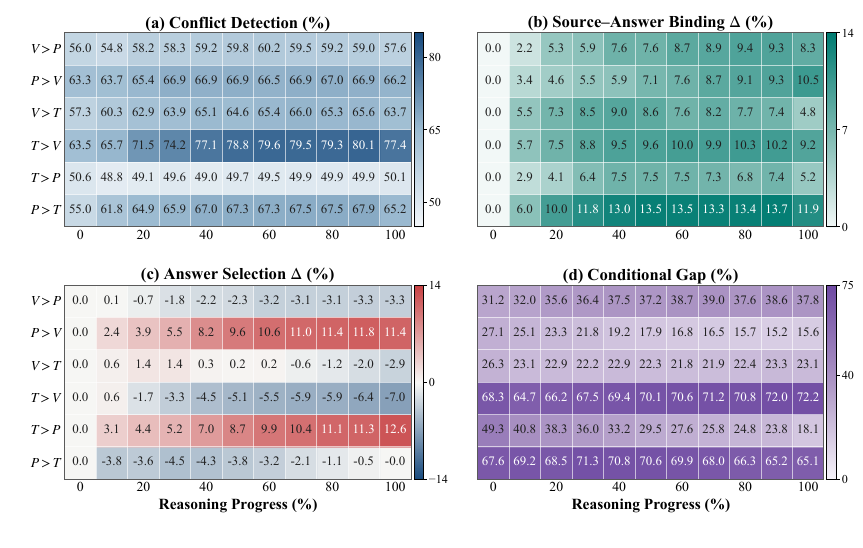}
\caption{Complete fixed prefix trajectories averaged over the four analyzed models. Panel (a) reports detection accuracy. Panels (b) and (c) report changes in binding and target selection relative to the empty prefix. Panel (d) reports the rate of competing selection among examples with correct binding.}
\label{fig:exp3-aggregate-trajectories}
\end{figure*}

\paragraph{Endpoint changes conceal distinct trajectories.}
Figure~\ref{fig:exp3-aggregate-trajectories} shows how the readouts evolve within the trace. In \(V{>}T\), selection first rises by \(1.4\%\), crosses below its initial level after \(60\%\) progress, and ends \(2.9\%\) lower. After reasoning begins, binding remains above its initial level and ends \(4.8\%\) higher. In \(P{>}T\), selection falls immediately and remains below its initial level until the complete prefix, where its net change returns to zero. Binding rises by \(10.0\%\) within the first \(20\%\) of the trace and ends \(11.9\%\) higher. The zero endpoint change in selection therefore conceals a substantial intermediate shift.

\begin{figure*}[tbp]
\centering
\includegraphics[width=0.98\linewidth]{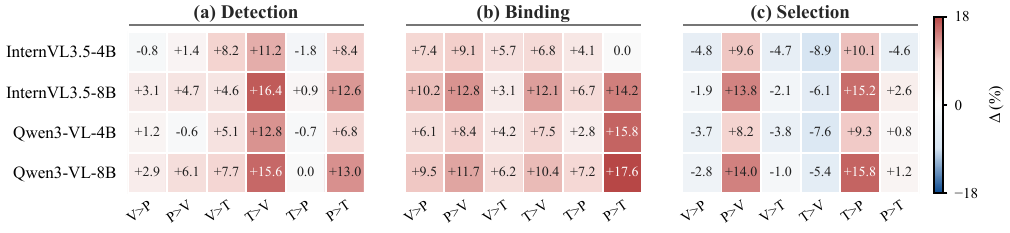}
\caption{Model-level endpoint changes in the fixed-prefix diagnostics. Cells report the change (\%) from the empty to complete prefix for conflict detection, source--answer binding, and target selection. Rows correspond to InternVL3.5 with CoT and Qwen3-VL-Thinking at 4B and 8B; columns cover the six directed conflict configurations, with the target source listed first.}
\label{fig:exp3-model-endpoints}
\end{figure*}

\paragraph{Variation among models.}
Figure~\ref{fig:exp3-model-endpoints} summarizes the change from the empty to complete prefix for each model and diagnostic. Within Qwen3-VL-8B-Thinking alone (fixed weights), binding rises across all six directions (from \(+6.2\%\) to \(+17.6\%\)), while selection declines on \(V{>}P\) (\(-2.8\%\)), \(V{>}T\) (\(-1.0\%\)), and \(T{>}V\) (\(-5.4\%\)) and rises on \(P{>}V\) (\(+14.0\%\)), \(T{>}P\) (\(+15.8\%\)), and \(P{>}T\) (\(+1.2\%\)), mirroring the within-checkpoint CoT pattern. In \(T{>}V\), binding remains stable or improves in all four models, while selection declines in every model. In \(P{>}T\), binding improves in three models, and selection changes range from \(-4.6\%\) to \(+2.6\%\), averaging to zero. At the complete prefix, the selection readout agrees with the generated answer in \(96.3\%\) to \(98.9\%\) of examples (Table~\ref{tab:exp3-macro-readouts}), closely tracking the generated answer.

\subsection{Attention, Length Normalization, and Trace Swap}
\label{app:attention-trajectories-models}

\begin{figure*}[tbp]
\centering
\includegraphics[width=0.90\textwidth]{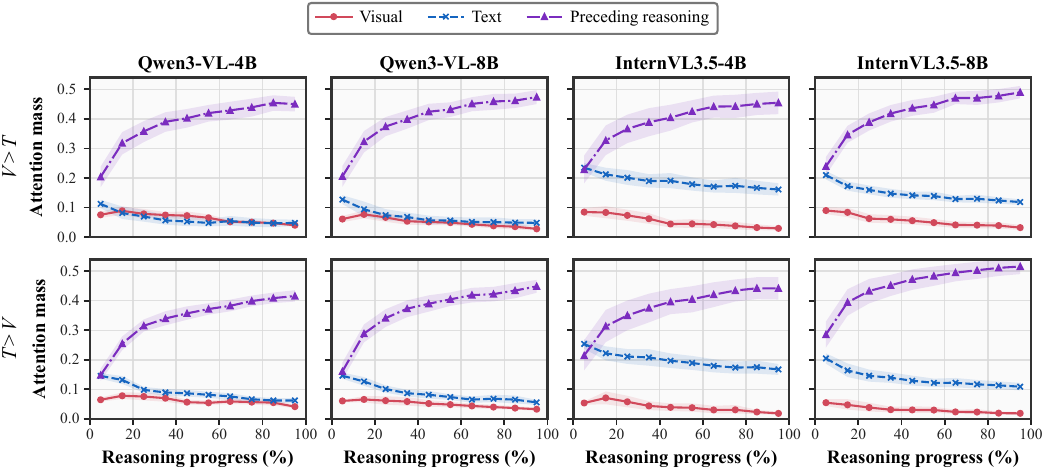}
\caption{Attention mass for each model in \(V{>}T\) (top) and \(T{>}V\) (bottom). The curves report the mass assigned to visual embeddings, textual context, and preceding reasoning over normalized progress. The target source appears first in each direction.}
\label{fig:exp4-model-attention-trajectories}
\end{figure*}

\paragraph{Consistency across models and target directions.}
Figure~\ref{fig:exp4-model-attention-trajectories} reports each model separately in \(V{>}T\) and \(T{>}V\). In all eight panels, the attention mass assigned to preceding reasoning increases from the first to the final interval, while the mass assigned to visual evidence and textual context decreases. Reasoning mass ranges from \(0.15\) to \(0.28\) in the first interval and from \(0.41\) to \(0.52\) in the final interval. The rise is steepest near the beginning of the trace and continues more gradually thereafter. The same trend appears in both target directions and across all four models.

Beyond the \(V{>}T\) and \(T{>}V\) trajectories shown in Figure~\ref{fig:exp4-model-attention-trajectories}, we compare the first and last three progress intervals in all six directed configurations. The late-minus-early change in attention mass assigned to preceding reasoning is positive in all 24 model--configuration combinations. Across the four models, the changes range from 14.8--17.8\% for \(V{>}P\), 14.5--17.4\% for \(P{>}V\), 14.0--16.9\% for \(V{>}T\), 13.9--17.2\% for \(T{>}V\), 13.8--16.6\% for \(T{>}P\), and 14.4--17.5\% for \(P{>}T\). The six-direction comparison extends this trend to all three source pairs.

\begin{figure}[tbp]
\centering
\includegraphics[width=0.90\columnwidth]{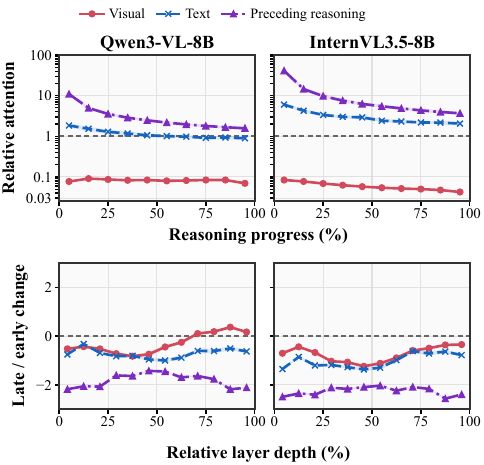}
\caption{Attention normalized by region length for the two 8B models in visual and textual conflicts. Upper panels report mean attention per position relative to uniform attention. Lower panels report the change in the logarithm of this ratio from early to late reasoning across relative layer depth. Dashed lines mark one above and zero below.}
\label{fig:exp4-length-corrected-attention}
\end{figure}

\paragraph{Aggregate mass and attention per position.}
Attention mass depends on the number of positions in a region. The reasoning region expands with every generated token, whereas the visual and textual regions remain fixed. Figure~\ref{fig:exp4-length-corrected-attention} applies the normalization in Equation~\ref{eq:attention-enrichment}. For both 8B models, relative attention to an average reasoning position decreases over the trace but remains above the uniform reference at every interval. The decrease appears at every relative layer depth.

The textual region differs quantitatively across the two models. Its relative attention approaches the uniform reference for Qwen3-VL-8B but remains above it for InternVL3.5-8B. For preceding reasoning, aggregate attention mass increases as relative attention per position decreases. Together, these measurements distinguish a growing regional share from declining relative attention per position.

\paragraph{Paired trace-swap intervention.}
To directly test the effect of the reasoning trace on final selection while holding input evidence, options, and source--answer support fixed, we swap completed reasoning traces (with original final answers removed) between the two directed questions of each paired instance in the 300-pair set. Table~\ref{tab:trace-swap} evaluates the \(N\) pairs per source pair whose two original traces reach different answers (\(2N\) directed questions). Among items whose binding readout remains correct under both the original and swapped-in traces (Binding Kept), \(70.4\%\) (InternVL3.5-8B) and \(79.0\%\) (Qwen3-VL-8B) change their selected answer after the swap, and \(67.9\%\) and \(76.8\%\) follow the answer reached by the swapped-in trace.

\begin{table}[htbp]
\centering
\scriptsize
\setlength{\tabcolsep}{3.0pt}
\begin{tabular}{@{}llrrrr@{}}
\toprule
Model & Pair & \(N\) & Binding Kept & Selection Change & Follow Rate \\
\midrule
InternVL3.5-8B & \(V\)--\(P\) & 87 & 77.0 & 66.4 & 64.2 \\
               & \(V\)--\(T\) & 22 & 43.2 & 63.2 & 57.9 \\
               & \(T\)--\(P\) & 70 & 90.7 & 75.6 & 73.2 \\
               & \textit{All} & 179 & 78.2 & 70.4 & 67.9 \\
\midrule
Qwen3-VL-8B & \(V\)--\(P\) & 95 & 75.8 & 78.5 & 76.4 \\
            & \(V\)--\(T\) & 34 & 66.2 & 73.3 & 71.1 \\
            & \(T\)--\(P\) & 83 & 47.0 & 83.3 & 80.8 \\
            & \textit{All} & 212 & 63.0 & 79.0 & 76.8 \\
\bottomrule
\end{tabular}
\caption{Paired trace-swap results (\%) at the completed prefix over the \(N\) paired instances (\(2N\) directed questions) whose original traces reach different answers, with original final answers removed. Selection Change and Follow Rate are computed among items whose binding remains correct before and after the swap (Binding Kept).}
\label{tab:trace-swap}
\end{table}

\subsection{TCRR Controls, Variance, and Generalization}
\label{app:tcrr-controls}

\begin{table*}[tbp]
\centering
\small
\setlength{\tabcolsep}{1.5pt}
\begin{tabular*}{\textwidth}{@{\extracolsep{\fill}}llrrrrrr@{}}
\toprule
Model & Method & \(V{>}P\) & \(P{>}V\) & \(V{>}T\) & \(T{>}V\) & \(T{>}P\) & \(P{>}T\) \\
\midrule
InternVL3.5-8B & CoT & \(45.96 \pm 2.25\) & \(91.03 \pm 0.72\) & \(42.52 \pm 1.50\) & \(50.52 \pm 2.00\) & \(62.78 \pm 2.04\) & \(24.72 \pm 2.02\) \\
               & +TCRR-Shuffle & \(47.83 \pm 0.67\) & \(90.58 \pm 0.35\) & \(44.07 \pm 0.81\) & \(49.34 \pm 1.12\) & \(61.87 \pm 0.95\) & \(25.46 \pm 1.68\) \\
               & +TCRR & \(52.11 \pm 1.44^{*\dagger}\) & \(90.25 \pm 0.50\) & \(50.73 \pm 1.01^{*\dagger}\) & \(54.21 \pm 1.15^{*\dagger}\) & \(66.93 \pm 0.66^{*\dagger}\) & \(27.68 \pm 0.12^{*\dagger}\) \\
\midrule
Qwen3-VL-8B & Thinking & \(54.33 \pm 2.89\) & \(86.87 \pm 0.70\) & \(51.17 \pm 1.40\) & \(39.92 \pm 0.82\) & \(71.63 \pm 0.80\) & \(28.99 \pm 1.91\) \\
            & +TCRR-Shuffle & \(55.63 \pm 2.38\) & \(85.94 \pm 1.14\) & \(52.77 \pm 0.60\) & \(39.68 \pm 1.19\) & \(70.84 \pm 1.52\) & \(30.37 \pm 1.31\) \\
            & +TCRR & \(61.06 \pm 2.80^{*\dagger}\) & \(92.12 \pm 1.01^{*\dagger}\) & \(60.46 \pm 3.29^{*\dagger}\) & \(44.86 \pm 2.00^{*\dagger}\) & \(75.70 \pm 0.55^{*\dagger}\) & \(40.16 \pm 1.01^{*\dagger}\) \\
\bottomrule
\end{tabular*}
\caption{Target accuracy (\%) as mean \(\pm\) standard deviation over three seeds. \(^{*}\) and \(^{\dagger}\) denote \(p<0.05\) for +TCRR against CoT/Thinking and against +TCRR-Shuffle, respectively (10,000-resample paired bootstrap over examples).}
\label{tab:tcrr-variance-sig}
\end{table*}

\begin{table*}[tbp]
\centering
\small
\setlength{\tabcolsep}{4.0pt}
\begin{tabular*}{\textwidth}{@{\extracolsep{\fill}}lllrrrrrr@{}}
\toprule
Model & Metric & Method & \(V{>}P\) & \(P{>}V\) & \(V{>}T\) & \(T{>}V\) & \(T{>}P\) & \(P{>}T\) \\
\midrule
InternVL3.5-8B & Competing (\%) & CoT & 33.09 & 11.02 & 40.52 & 68.88 & 24.29 & 57.03 \\
               &                & +TCRR & 23.68 & 11.82 & 26.07 & 63.82 & 16.23 & 51.54 \\
               & Target (\%)    & CoT & 63.64 & 86.80 & 55.31 & 28.38 & 71.85 & 38.68 \\
               &                & +TCRR & 73.27 & 85.87 & 70.17 & 33.66 & 80.30 & 44.45 \\
\midrule
Qwen3-VL-8B & Competing (\%) & Thinking & 35.03 & 13.38 & 23.50 & 81.95 & 11.00 & 63.08 \\
            &                & +TCRR & 25.00 & 7.98 & 10.81 & 75.15 & 3.11 & 45.61 \\
            & Target (\%)    & Thinking & 61.86 & 84.16 & 72.98 & 15.74 & 86.33 & 32.96 \\
            &                & +TCRR & 72.16 & 89.85 & 86.18 & 22.70 & 94.47 & 50.88 \\
\bottomrule
\end{tabular*}
\caption{Competing-answer selection rate and target accuracy (\%, mean over three seeds) among items with correct binding at the completed prefix on the shared reasoning traces.}
\label{tab:tcrr-binding-conditioned}
\end{table*}

\paragraph{Correspondence between tokens and ratios.}
For each example, the shuffle control permutes \(g_{i,t}\) among tokens within each normalized-progress interval used for the trajectory analysis. This changes the token--ratio correspondence while preserving the trace, ratio values, their distribution across progress intervals, and the total attention assigned to reasoning. Full TCRR exceeds this control in all six Qwen3-VL directions by \(4.86\%\) to \(9.79\%\) and in five InternVL3.5 directions by \(2.22\%\) to \(6.66\%\). In \(P{>}V\) for InternVL3.5, the control is higher by \(0.33\%\).

The mean advantage over the control is \(3.8\%\) for InternVL3.5 and \(6.5\%\) for Qwen3-VL. The control improves over the original reasoning condition by \(0.27\%\) and \(0.39\%\), respectively. The gap between full and shuffled routing shows that token-level ratio assignment contributes substantially to the observed gain.

\begin{figure}[tbp]
\centering
\includegraphics[width=0.98\columnwidth]{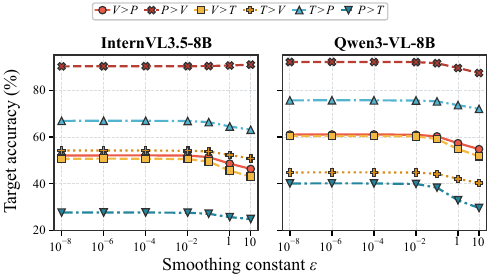}
\caption{Target accuracy across smoothing constants for both models and all directed conflict configurations. The bold tick marks \(\epsilon=10^{-6}\), used in the main experiments.}
\label{fig:tcrr-epsilon-sensitivity}
\end{figure}

\paragraph{Sensitivity to the smoothing constant.}
Figure~\ref{fig:tcrr-epsilon-sensitivity} shows the sensitivity analysis over seven values of \(\epsilon\), ranging from negligible smoothing to substantial attenuation of the routing update. All other settings are held fixed. Each directed conflict configuration is reported separately for both models.

Performance remains nearly unchanged for \(\epsilon\leq10^{-2}\). The selected value, \(\epsilon=10^{-6}\), lies on this stable low-\(\epsilon\) plateau. Larger values progressively attenuate the routing update and its gains.

Let \(\mu=\mathbb E_a[g]\) in the normalized update of Equation~\ref{eq:tcrr-normalized-routing}. Subtracting the original attention distribution gives
\begin{equation}
\widetilde a_t-a_t
=
\frac{
a_t\bigl(g_{i,t}-\mu\bigr)
}{
\mu+\epsilon
}.
\label{eq:tcrr-smoothing-effect}
\end{equation}
Because \(a_t>0\) for visible positions and \(\mu+\epsilon>0\), the sign of the change matches that of \(g_{i,t}-\mu\). Ratios above \(\mu\) gain attention, while those below \(\mu\) lose attention. For fixed \(a\) and \(g\), \(\epsilon\) appears only in the common factor \((\mu+\epsilon)^{-1}\). Thus, the tokens that gain or lose attention are invariant for every \(\epsilon>0\), while increasing \(\epsilon\) reduces the magnitude of the redistribution and recovers the original distribution as \(\epsilon\to\infty\).

\paragraph{Seed variance and statistical significance.}
Table~\ref{tab:tcrr-variance-sig} reports three-seed means and standard deviations together with example-level paired bootstrap tests (\(10{,}000\) resamples; all methods share each seed's trace). TCRR significantly exceeds both CoT/Thinking and +TCRR-Shuffle (\(p<0.05\)) in all 11 of 12 settings where its mean is higher, with seed standard deviations at most \(3.29\%\).

\paragraph{Binding-conditioned effect and answer-stage controls.}
Table~\ref{tab:tcrr-binding-conditioned} evaluates final answers specifically on items whose completed-prefix binding readout is correct on the shared trace: TCRR lowers competing-answer selection by \(6.9\) and \(10.0\) percentage points on average across the six configurations and raises target accuracy by \(7.2\) and \(10.4\) points. Table~\ref{tab:tcrr-answer-stage} compares TCRR with six answer-stage interventions applied to the identical traces (protocols in Appendix~\ref{app:model-conditions}). TCRR attains the highest six-configuration mean on both models (\(56.99\%\) and \(62.39\%\)) and improves both directions in five of six (model, source-pair) combinations; TVC-style source reinjection and trace blocking reduce \(P{>}V\) accuracy.

\begin{table*}[tbp]
\centering
\small
\setlength{\tabcolsep}{4.0pt}
\begin{tabular*}{\textwidth}{@{\extracolsep{\fill}}llrrrrrrr@{}}
\toprule
Model & Method & \(V{>}P\) & \(P{>}V\) & \(V{>}T\) & \(T{>}V\) & \(T{>}P\) & \(P{>}T\) & Avg. \\
\midrule
InternVL3.5-8B & CoT & 45.96 & \underline{91.03} & 42.52 & 50.52 & 62.78 & 24.72 & 52.92 \\
               & +PASTA & 50.78 & \textbf{91.24} & 47.68 & 53.42 & \underline{67.31} & 26.46 & \underline{56.15} \\
               & +Restate & 49.17 & 90.74 & 45.86 & 53.08 & 64.32 & \textbf{28.41} & 55.26 \\
               & +Block & 49.66 & 81.47 & \underline{51.93} & 48.88 & 61.49 & 25.07 & 53.08 \\
               & +Reinject & \underline{53.08} & 85.37 & \textbf{52.41} & \underline{53.62} & \textbf{67.37} & 23.94 & 55.97 \\
               & +VCD & \textbf{53.27} & 83.13 & 50.46 & 47.06 & -- & -- & -- \\
               & +DoLa & 47.68 & 89.17 & 44.86 & 49.63 & 64.28 & 25.94 & 53.59 \\
               & +TCRR & 52.11 & 90.25 & 50.73 & \textbf{54.21} & 66.93 & \underline{27.68} & \textbf{56.99} \\
\midrule
Qwen3-VL-8B & Thinking & 54.33 & 86.87 & 51.17 & 39.92 & 71.63 & 28.99 & 55.49 \\
            & +PASTA & 58.62 & \underline{90.13} & 56.74 & 43.89 & \underline{76.94} & 33.08 & 59.90 \\
            & +Restate & 57.46 & 88.73 & 55.32 & 43.57 & 73.84 & \underline{33.27} & 58.70 \\
            & +Block & 58.39 & 82.73 & 57.06 & 38.47 & 67.54 & 30.13 & 55.72 \\
            & +Reinject & 60.37 & 82.24 & \textbf{61.63} & \textbf{46.45} & \textbf{77.81} & 31.27 & \underline{59.96} \\
            & +VCD & \textbf{61.73} & 81.47 & 59.87 & 36.71 & -- & -- & -- \\
            & +DoLa & 55.94 & 87.53 & 53.26 & 39.57 & 73.08 & 30.47 & 56.64 \\
            & +TCRR & \underline{61.06} & \textbf{92.12} & \underline{60.46} & \underline{44.86} & 75.70 & \textbf{40.16} & \textbf{62.39} \\
\bottomrule
\end{tabular*}
\caption{Mean target accuracy (\%) over three seeds for answer-stage methods applied to the identical completed reasoning traces. Bold and underlined entries rank first and second per model.}
\label{tab:tcrr-answer-stage}
\end{table*}

\paragraph{Reasoning length, item difficulty, additional models, and public benchmarks.}
Table~\ref{tab:tcrr-length-difficulty} stratifies items into equal thirds by trace token count and by baseline item difficulty within each configuration before pooling across configurations: TCRR improves every pooled group, with larger gains on long traces than on short traces. Table~\ref{tab:tcrr-more-models} evaluates Gemma4-12B (same-checkpoint reasoning activation, different architecture) and VL-Rethinker-7B (RL post-trained reasoning model) using the same \(\epsilon=10^{-6}\) without retuning, improving 11 of 12 settings (\(+3.74\) and \(+4.55\) points on average). Finally, Table~\ref{tab:tcrr-general-benchmarks} evaluates non-conflict and public hallucination benchmarks in their native formats: TCRR preserves accuracy on KC-Triad Same, MMStar~\citep{chen2024mmstar}, and POPE~\citep{li2023pope}, and improves accuracy on HallusionBench~\citep{guan2024hallusionbench}.

\begin{table*}[tbp]
\centering
\small
\setlength{\tabcolsep}{4.5pt}
\begin{tabular*}{\textwidth}{@{\extracolsep{\fill}}llrrrrrr@{}}
\toprule
& & \multicolumn{3}{c}{Reasoning-Trace Length} & \multicolumn{3}{c}{Item Difficulty} \\
\cmidrule(lr){3-5}\cmidrule(lr){6-8}
Model & Method & Short & Medium & Long & Easy & Moderate & Hard \\
\midrule
InternVL3.5-8B & CoT & 52.03 & 50.03 & 54.83 & 81.05 & 55.03 & 20.80 \\
               & +TCRR & 54.80 & 54.07 & 60.42 & 84.29 & 62.41 & 22.58 \\
               & \(\Delta\) & \(+2.77\) & \(+4.04\) & \(+5.59\) & \(+3.24\) & \(+7.38\) & \(+1.78\) \\
\midrule
Qwen3-VL-8B & Thinking & 54.95 & 49.12 & 60.42 & 83.32 & 59.05 & 22.12 \\
            & +TCRR & 60.35 & 57.62 & 67.58 & 88.26 & 68.54 & 28.76 \\
            & \(\Delta\) & \(+5.40\) & \(+8.50\) & \(+7.16\) & \(+4.94\) & \(+9.49\) & \(+6.64\) \\
\bottomrule
\end{tabular*}
\caption{Target accuracy (\%) pooled across the six configurations by within-configuration trace-length thirds (token count) and item-difficulty thirds (share of Table~\ref{tab:exp1-model-accuracy} models answering correctly under baseline B).}
\label{tab:tcrr-length-difficulty}
\end{table*}

\begin{table*}[tbp]
\centering
\small
\setlength{\tabcolsep}{2.2pt}
\begin{tabular*}{\textwidth}{@{\extracolsep{\fill}}llrrrrrrr@{}}
\toprule
Model & Method & \(V{>}P\) & \(P{>}V\) & \(V{>}T\) & \(T{>}V\) & \(T{>}P\) & \(P{>}T\) & Avg. \\
\midrule
Gemma4-12B & Reasoning & 68.17 (1.59) & 69.60 (1.40) & 57.53 (2.00) & 40.91 (1.99) & 83.86 (0.55) & 30.73 (1.17) & 58.47 \\
           & +TCRR & 72.11 (1.50) & 72.87 (1.01) & 63.47 (1.60) & 46.11 (2.07) & 83.42 (0.95) & 35.27 (1.50) & 62.21 \\
\midrule
VL-Rethinker-7B & Reasoning & 52.61 (1.07) & 80.00 (1.64) & 67.00 (1.78) & 29.68 (1.88) & 58.42 (1.82) & 46.47 (1.10) & 55.70 \\
                & +TCRR & 58.11 (1.64) & 82.73 (1.30) & 71.47 (1.42) & 36.24 (1.75) & 63.07 (2.14) & 49.87 (0.95) & 60.25 \\
\bottomrule
\end{tabular*}
\caption{Zero-tuning transfer of TCRR (\(\epsilon=10^{-6}\)) to additional models: mean target accuracy (\%) over three seeds, with seed standard deviations in parentheses.}
\label{tab:tcrr-more-models}
\end{table*}

\begin{table*}[tbp]
\centering
\small
\setlength{\tabcolsep}{2.5pt}
\begin{tabular*}{\textwidth}{@{\extracolsep{\fill}}llrrrr@{}}
\toprule
Model & Method & KC-Triad Same & MMStar & HallusionBench & POPE \\
\midrule
InternVL3.5-8B & CoT & \(95.01 \pm 0.29\) & \(64.64 \pm 0.66\) & \(63.45 \pm 0.64\) & \(87.96 \pm 0.23\) \\
               & +TCRR & \(95.22 \pm 0.31\) & \(65.00 \pm 0.47\) & \(65.31 \pm 0.75\) & \(88.10 \pm 0.18\) \\
               & \(\Delta\) [95\% CI] & \(+0.21\;[-0.15,+0.57]\) & \(+0.36\;[-0.20,+0.92]\) & \(+1.86\;[+0.85,+2.86]\) & \(+0.14\;[+0.01,+0.27]\) \\
\midrule
Qwen3-VL-8B & Thinking & \(96.70 \pm 0.13\) & \(66.16 \pm 1.15\) & \(70.48 \pm 0.58\) & \(88.20 \pm 0.14\) \\
            & +TCRR & \(96.64 \pm 0.12\) & \(66.40 \pm 1.08\) & \(71.21 \pm 0.32\) & \(88.18 \pm 0.16\) \\
            & \(\Delta\) [95\% CI] & \(-0.06\;[-0.16,+0.05]\) & \(+0.24\;[-0.27,+0.75]\) & \(+0.73\;[-0.04,+1.49]\) & \(-0.02\;[-0.05,+0.01]\) \\
\bottomrule
\end{tabular*}
\caption{Accuracy (\%, mean \(\pm\) SD over three seeds) and paired differences \(\Delta\) with 95\% bootstrap confidence intervals on non-conflict tasks (KC-Triad Same, MMStar) and public hallucination benchmarks in native yes/no format (HallusionBench aAcc, POPE mean over random/popular/adversarial splits).}
\label{tab:tcrr-general-benchmarks}
\end{table*}

\end{document}